\documentclass[10pt,twocolumn,letterpaper]{article}

\newif\ifarxiv
\arxivtrue

\ifarxiv
  \usepackage[pagenumbers]{wacv}
\else
  \usepackage{wacv}
\fi

\usepackage{tabularx}
\newcolumntype{Z}{>{\centering\arraybackslash}X}
\usepackage{amsthm}
\usepackage{dsfont}

\newcommand{\argmax}{\operatorname*{arg\,max}}

\theoremstyle{definition}

\theoremstyle{plain}

\newtheorem{proposition}{Proposition}

\definecolor{wacvblue}{rgb}{0.21,0.49,0.74}
\usepackage[breaklinks,colorlinks,allcolors=wacvblue]{hyperref}

\title{SEAS: Sequential Evidence Accumulation with Anytime-Valid Stopping for Microscopic Waterfowl Down and Feather Classification}

\author{Daewoong Kim \qquad Haehyun Cho \qquad Changhoon Kim\textsuperscript{$\dagger$}\\
Soongsil University, Seoul, Republic of Korea\\
{\tt\small 8330kdw@soongsil.ac.kr, haehyun@ssu.ac.kr, kch@ssu.ac.kr}
}

\begin{document}

\ifarxiv
  \AddToShipoutPicture*{\AtTextUpperLeft{\put(0,\LenToUnit{0.2in}){\parbox[b]{\textwidth}{\centering\scriptsize
    \copyright~2027 IEEE. Personal use of this material is permitted. Permission from IEEE must be obtained for all other uses, in any current or future media, including reprinting/republishing this material for advertising or promotional purposes, creating new collective works, for resale or redistribution to servers or lists, or reuse of any copyrighted component of this work in other works.}}}}
\fi

\maketitle
\begingroup
\renewcommand\thefootnote{}
\footnotetext{\textsuperscript{$\dagger$}Corresponding author.}
\endgroup
\begin{abstract}
Quality grading in the down and feather industry depends on classifying waterfowl samples under the microscope. Classifying these microscopy images with a standard deep learning pipeline runs into two coupled challenges. First, image resizing discards the high-frequency detail that carries species-level information. Second, only a small subset of image regions contains diagnostic content. We present \textbf{SEAS} (\textbf{S}equential \textbf{E}vidence \textbf{A}ccumulation with anytime-valid \textbf{S}topping), which reads an image in three stages. The first determines which regions reach the classifier, the second the order in which they do, and the third when reading stops. SEAS decomposes the image into native-resolution patches and scores each by its local standard deviation, which both drops the background patches and sets the reading order. It reduces each patch to a single predicted class and accumulates a log-likelihood ratio for every class until one reaches a boundary set by the target error rate. On our dataset, SEAS raises the accuracy of the same backbone from 92.83\% to 97.86\%. Relative to running that backbone once on a resized input, passing every patch through it costs 40 times as much, while SEAS costs 1.97 times as much.
Code is available at \url{https://github.com/Robust-Perception-Group/SEAS}.
\end{abstract}
\section{Introduction}
\label{sec:introduction}
Image classification has advanced through convolutional architectures~\cite{resnet, ConvNeXt} and attention-based ones~\cite{ViT, swin, liu2022swin}. All of them take an image far smaller than a high-resolution microscopy image provides, and resizing to meet that requirement attenuates the high-frequency structure on which the task depends.
In fine-grained texture classification via high-resolution microscopy, images are captured at resolutions far above the input size a backbone takes~\cite{fan2020microscopic}. One such task is the grading of waterfowl down and feather~\cite{kozak2021goose}. It follows an international test-method standard~\cite{idfb2023} and turns on two axes, species and part, giving four grades that carry different prices. Those four grades are the classes the system predicts, and a system is therefore judged not only by overall accuracy but also how often it assigns each class wrongly. Under the current standard an inspector determines the grade by eye, reading the nodes on the barbules at $70\times$ magnification or higher~\cite{idfb2023}.
To support this step, prior work has applied automated visual inspection in industrial settings~\cite{babic2021image, hutten2024deep}, but two coupled challenges remain unresolved.
 
\begin{figure}[t]
   \centering
   \setlength{\abovecaptionskip}{4pt}
   \includegraphics[width=\linewidth]{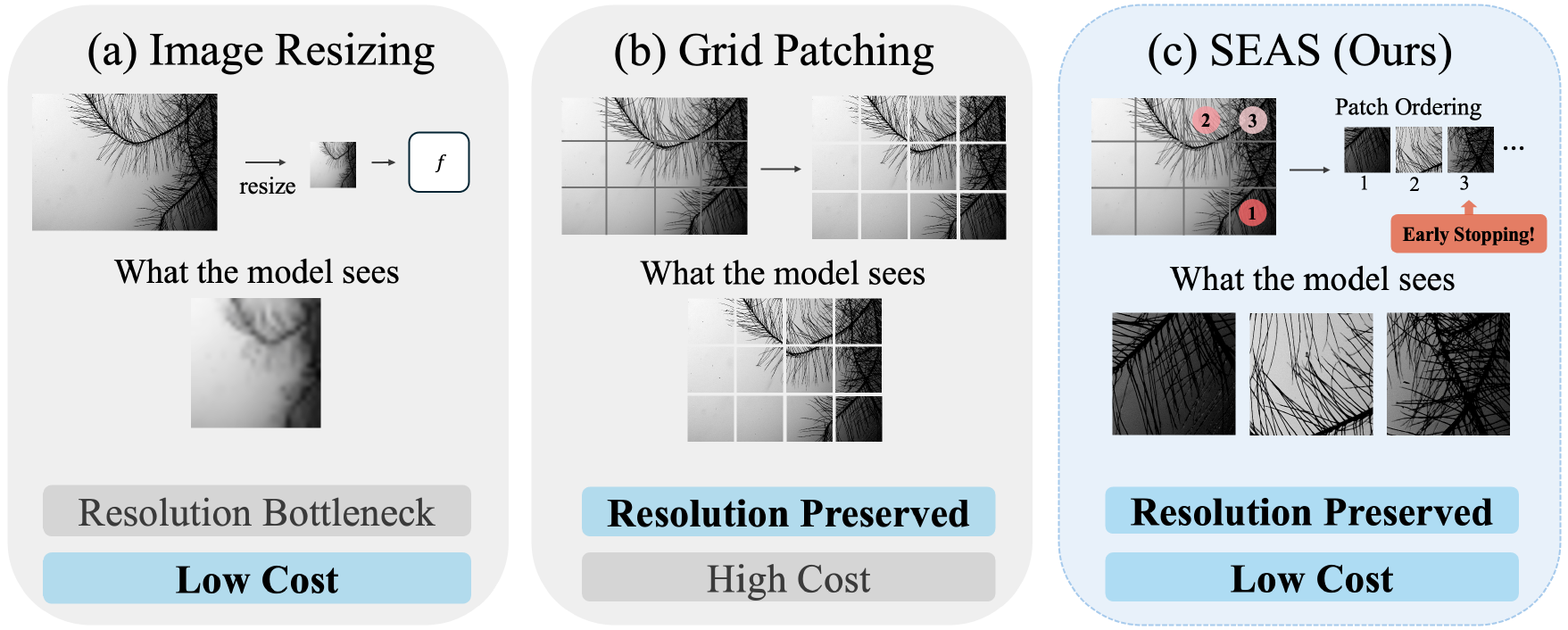}
   \caption{\textbf{Motivation.} 
   (a) Resizing the whole image costs one forward pass but removes the micro-structural cues on which the class turns. (b) Reading the image as a grid of native-resolution patches keeps those cues at the cost of a forward pass per patch. (c) \textbf{SEAS} keeps them at a fraction of that cost, reading the most textured patches first and stopping once one class has accumulated enough evidence.     
   }
   \vspace{-0.1in}  
   \label{fig:motivation}
\end{figure}

The first challenge is the \textit{loss of micro-structural detail induced by image resizing}. 
Microscopy images are captured at substantially higher resolutions than those used by standard visual backbones. Downsampling the entire image attenuates high-frequency information, an effect that has been repeatedly observed in high-resolution visual recognition~\cite{koziarski2018lowres, sabottke2020resolution, VarAD}. This degradation disproportionately affects fine-scale structures and is particularly harmful in fine-grained recognition, where discriminative information is carried by small, localized patterns~\cite{cai2019lowres}.
In our setting, this discriminative information is encoded in micro-structural feather patterns~\cite{brom1986microscopic, lee2016microscopic} that occupy only a few pixels at the native resolution. As illustrated in Fig.~\ref{fig:motivation}(a) and documented in Sec.~\ref{sec:resolution}, these patterns are easily suppressed by image resizing. Once discarded, this information cannot be recovered by the backbone. We therefore avoid resizing and classify the image as a grid of native-resolution patches.
 
The second challenge is the \textit{spatial heterogeneity of discriminative evidence}. 
Only a small fraction of each microscopy image contains diagnostic micro-structures, as Fig.~\ref{fig:visualization} shows. This heterogeneity is common in fine-grained microscopy~\cite{fan2020microscopic, bergner2023iterative} and makes exhaustive native-resolution processing inefficient. Processing the image as native-resolution patches avoids image resizing, but evaluating every patch incurs substantial computation on uninformative regions, as illustrated in Fig.~\ref{fig:motivation}(b). 
 
To address both challenges, we propose \textbf{SEAS} (\textbf{S}equential \textbf{E}vidence \textbf{A}ccumulation with anytime-valid \textbf{S}topping), illustrated in Fig.~\ref{fig:motivation}(c). SEAS decomposes each image into native-resolution patches and processes them in decreasing order of the standard deviation of their pixel intensities. Each patch contributes a vote for one class. 
Inference stops once the accumulated evidence for any class crosses a boundary determined by the target error rate. None of these steps changes the per-patch classifier, so the same construction runs on each of the four backbones we evaluate (Sec.~\ref{sec:backbone}).

The main contributions are:
\begin{enumerate}
\item We introduce a native-resolution classification framework that processes high-resolution microscopy images as selectively ordered patches, preserving fine-grained visual evidence without modifying the backbone architecture.
 
\item We develop a sequential stopping rule that derives its boundary directly from a target error rate. The rule adaptively determines how many patches to evaluate for each image, rather than fixing the number in advance.
 
\item SEAS achieves $97.86\%$ accuracy at $8.73$~GFLOPs per image, compared with $92.83\%$ accuracy for the same backbone on a resized input. Exhaustive evaluation of the same native-resolution patch grid requires $177.72$~GFLOPs.
\end{enumerate}
\begin{figure*}[t!]
    \centering
    \setlength{\abovecaptionskip}{4pt}
    \includegraphics[width=\textwidth]{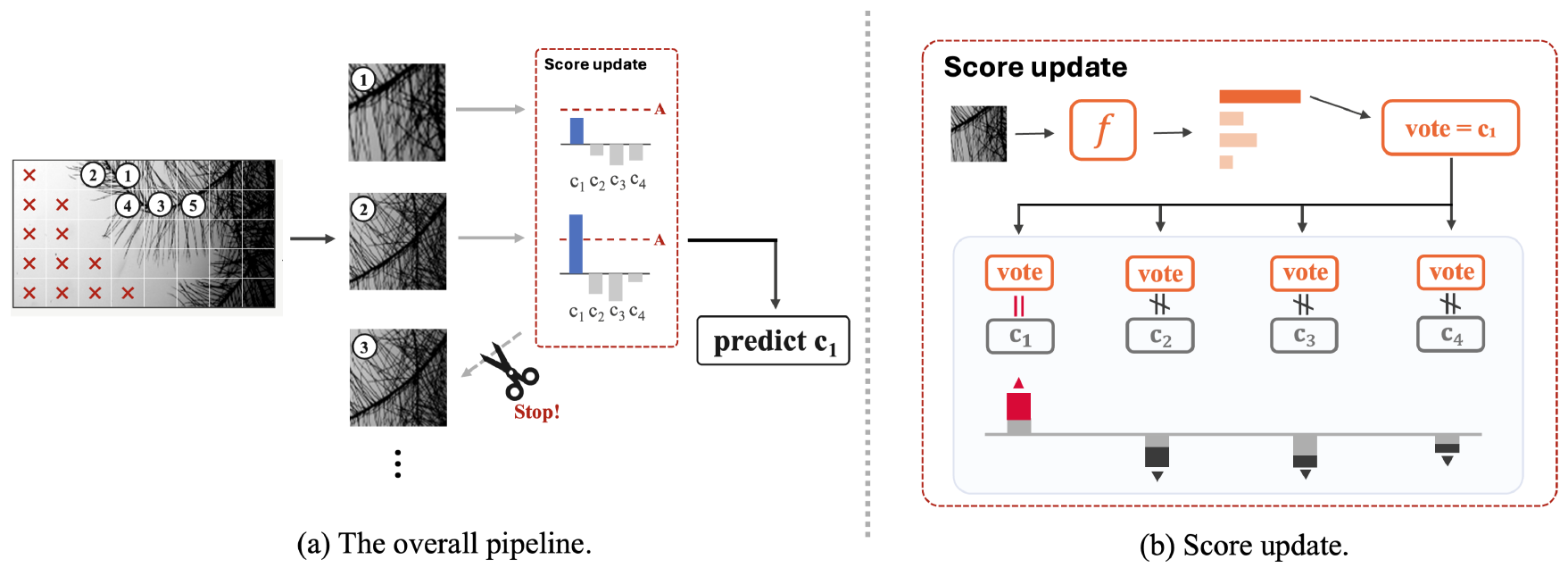}
    \caption{\textbf{Proposed method.} (a) An image is cut into a grid of native-resolution patches. A single variance score both drops the background patches and sets the numbered reading order, most textured first. Every patch that is read updates the score of all four classes, and reading stops at the first score to reach the boundary $A$. Its class is the prediction, and the patches after the stop are never computed. (b) One patch produces that update. It passes through the per-patch classifier $f$, and its posterior is reduced to a vote for the class it ranks first. That class's score rises and the other three fall.}
    \vspace{-0.1in} 
    \label{fig:proposed_architecture}
\end{figure*}
 
\section{Related works}
\label{sec:related_works}
 
\subsection{Microscopic feather identification}
\label{sec:related:feather}
 
The micro-elements of avian barbules, the nodes, spines, and prongs, carry species-level discriminative information, and identification has traditionally proceeded by manual microscopic inspection of characters such as node shape and pigment distribution, a procedure that rests on the judgment of the examiner~\cite{brom1986microscopic, idfb2023}.
 
To address this limitation of manual inspection, the field has turned to automated analysis, where deep learning is widely used~\cite{ali2025applications, xing2017deep, xun2024microsnoop}. Feather classification has followed the same path. Early work combined image features with a support vector machine~\cite{wang2010revised}, and deep networks followed on adjacent animal fibers such as wool and mohair~\cite{yildiz2020identification}. More recent work uses detection-then-classification pipelines~\cite{belko2021two} and attention modules for duck down~\cite{jiang2024duck}.

\subsection{Region selection in fine-grained recognition}
\label{sec:related:fgvc}
 
The characters that identify a sample occupy a small part of a large image, so which parts to read becomes a question in its own right. Fine-grained recognition studies that question, and its methods select the regions they will classify rather than taking the image whole.
 
NTS-Net~\cite{yang2018learning} scores candidate regions for how informative they are and passes the highest-scoring ones to a second network. WS-DAN~\cite{hu2019see} crops the regions its attention maps highlight, and HERBS~\cite{chou2023fine} keeps a fixed number of high-confidence feature points instead. IPS~\cite{bergner2023iterative} addresses images too large to process at once, and picks a fixed number of patches to aggregate into one prediction. Multiple instance learning aggregates every patch with learned weights~\cite{ilse2018attention, lu2021data, shao2021transmil}.
 
Across these methods the number of regions is set before any image arrives, so how much of an image gets read does not depend on how much evidence that image carries. SEAS leaves that number to the image. It is decided while the image is being read, from patches at the resolution the sensor produced.
 
\subsection{Adaptive computation and stopping criteria}
\label{sec:related:adaptive}
 
Adaptive computation lets easier inputs consume fewer operations than harder ones. BranchyNet~\cite{teerapittayanon2016branchynet} exits at the earliest side branch whose entropy falls below a threshold, MSDNet~\cite{huang2018multi} places classifiers along a multi-scale backbone, and DeeBERT~\cite{xin2020deebert} and PABEE~\cite{zhou2020bert} extend the construction to transformer encoders. DynamicViT~\cite{rao2021dynamicvit} and ToMe~\cite{bolya2022token} shorten the token sequence instead. What is added or skipped in all of these lies inside the backbone, a layer or a token, and how much to use is decided by a confidence threshold, an agreement rule, or a keep rate, none of which is an error rate.
 
Sequential analysis instead puts the guarantee on the error rate itself and lets it hold at a stopping time chosen from the data. Wald's sequential probability ratio test~\cite{wald1945} accumulates a log-likelihood ratio over observations and stops at a boundary set from the target error rate, and Ville's inequality~\cite{ville1939}, in its supermartingale form~\cite{ramdas2023game}, bounds the probability that a non-negative supermartingale ever crosses a level, which is what an anytime-valid guarantee rests on. The construction has been extended to deep networks for early classification of time series~\cite{ebihara2021sequential, miyagawa2021power, ebihara2025learning}, where the sequence is given by the data and the likelihood ratio is estimated by a network trained for that purpose.
 
A single static image sits outside both settings, since it supplies no sequence of its own. SEAS constructs one from the patches of an image, so what it skips is a patch rather than a layer or a token, and it reads the likelihood ratio off a confusion matrix counted once on a calibration split rather than from a network trained for it. The backbone is therefore trained as an ordinary classifier and left unchanged.
\section{Proposed methodology}
\label{sec:methodology}
 
SEAS processes an image in three stages, shown in Fig.~\ref{fig:proposed_architecture}. It decomposes the image into native-resolution patches, orders them so that texture-rich regions come first (Sec.~\ref{sec:patch_sequence}), and reads them one at a time until it can commit to a class (Sec.~\ref{sec:sequential_stopping}). Only the per-patch classifier is trained, and the stopping rule is calibrated once afterwards without learning.
 
\subsection{Native-resolution patch sequence}
\label{sec:patch_sequence}
 
\paragraph{Patch grid and classifier.}
Given a patch side length $L$, an image of $H \times W$ pixels is covered by an $M \times N$ grid of patches $\mathcal{G}_{i,j}$, with $M = \lceil H/L \rceil$ and $N = \lceil W/L \rceil$. The grid tiles the image without overlap in the interior, and the last row and column are aligned flush with the image edge, which makes them overlap their neighbors unless $L$ divides both $H$ and $W$. Each patch inherits the label of its source image during training, which expands the training set by a factor of $M \cdot N$ without interpolation artifacts.
 
We write $f \colon \mathbb{R}^{L \times L \times 3} \rightarrow \mathbb{R}^{|\mathcal{C}|}$ for the per-patch classifier trained on these patches, where the label space $\mathcal{C}$ holds the four classes of Sec.~\ref{sec:introduction}. It takes one patch cut from the image without resizing and returns one logit per class, and a softmax over those logits gives the posterior.
 
\paragraph{Variance ordering.}
Many patches fall on background or homogeneous regions, so we filter and order the sequence before reading it. Each patch $\mathcal{G}_{i,j}$ carries a score $\sigma_{i,j}$, the standard deviation of its normalized pixel intensities taken over both spatial axes and all three color channels. The intensities are standardized by the per-channel statistics under which $f$ is trained, which puts the score in units of those statistics and not on the pixel range.
 
A constant patch scores zero, the score grows with local contrast, and computing it needs no forward pass through $f$. Patches with $\sigma_{i,j} \le \tau_{\mathrm{bg}}$ are discarded, and the remaining $T$ patches are the \emph{active} ones, read in descending order of $\sigma_{i,j}$. The background threshold $\tau_{\mathrm{bg}}$ is set from the sweep of Appendix~\ref{app:bgthr}, which measures the range over which the target error rate still holds, and Sec.~\ref{sec:exp_details} gives the value it takes.
 
\subsection{Sequential stopping}
\label{sec:sequential_stopping}
 
\begin{figure}[t]
   \centering
   \setlength{\abovecaptionskip}{4pt}
   \includegraphics[width=\linewidth]{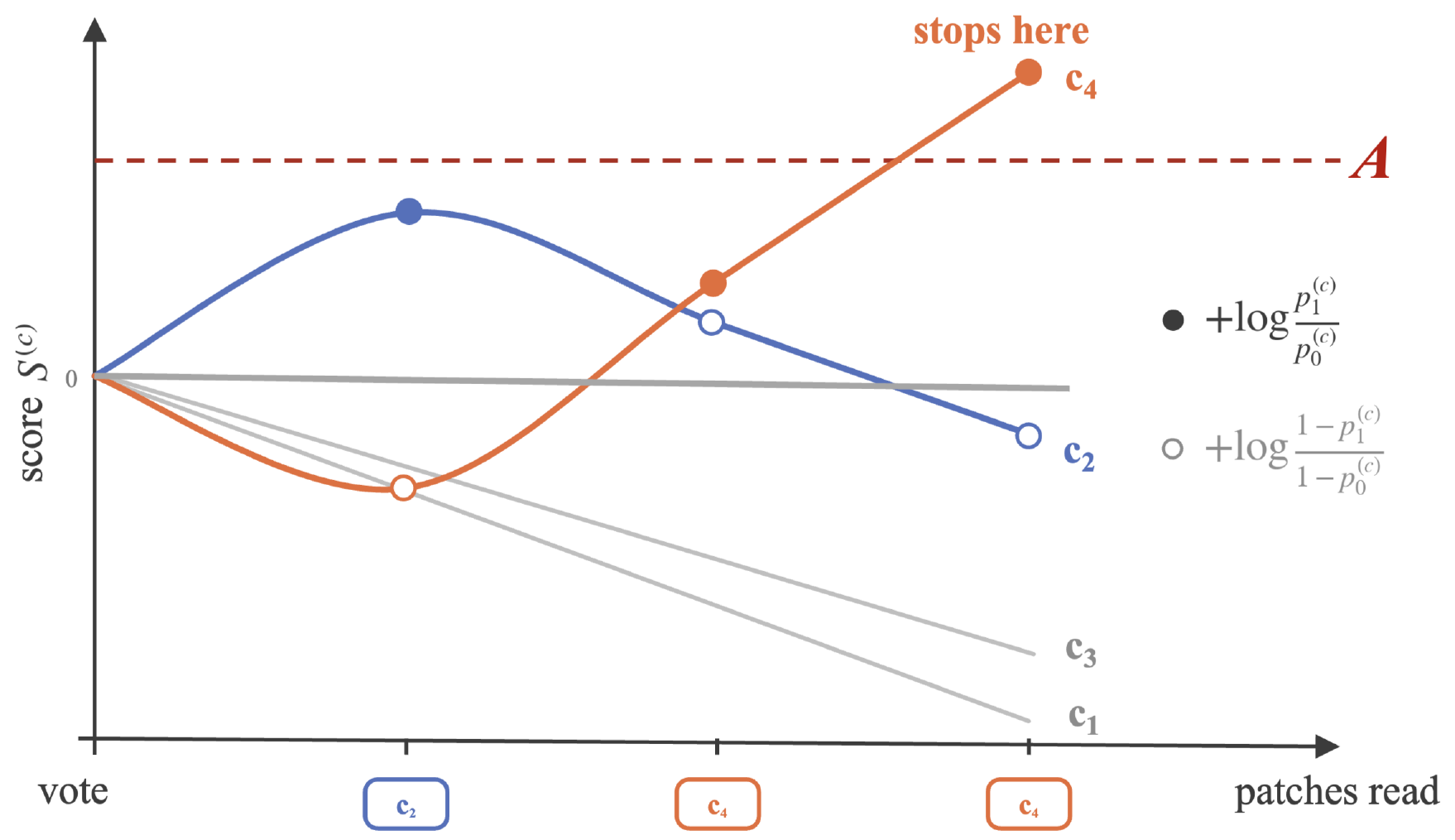}
   \caption{\textbf{Sequential stopping.} The scores of the four classes $c_1$ to $c_4$ as the patches of one image are read, with each patch's vote in the box below the axis. A vote raises the score of the class it names and lowers the other three by the two terms of Eq.~(\ref{eq:llr}). Reading stops at the third patch, where $S^{(c_4)}$ reaches $A$ and the image is assigned $c_4$.}
   \label{fig:stopping}
   \vspace{-0.1in} 
\end{figure}

\paragraph{One-hot patch outputs.}
Patch $k$ is passed through the per-patch classifier $f$ as it is read. We do not accumulate the posterior it returns, but reduce it by $\argmax$ to a one-hot vector $Z_k \in \{0,1\}^{|\mathcal{C}|}$, which sets the entry of the class it ranks first to one and the rest to zero. We call that class the vote of patch $k$. A posterior mean, the average of the posteriors of the patches read so far, weights each patch by its confidence, while a vote count bounds what any single patch can contribute. Each entry $Z_k^{(c)}$ is then a Bernoulli variable whose distribution is fixed by a single number. Appendix~\ref{app:verification} aggregates the full posteriors over the same patches and reports the difference.
 
\paragraph{Two rates per class.}
$Z_k^{(c)}$ equals one at a rate that depends on which class the image belongs to, so two rates are needed for each class. Write $H_1^{(c)}$ for the hypothesis that the image belongs to $c$ and $H_0^{(c)}$ for its complement, that the image belongs to one of the other $|\mathcal{C}|-1$ classes, and let $p_1^{(c)}$ and $p_0^{(c)}$ be the rate under each. Both are estimated from a single table fixed once after training,
\begin{align}
    p_1^{(c)} &= \mathbf{R}_{c,c},
      \label{eq:p1}\\[2pt]
    p_0^{(c)} &= \mathbf{R}_{i^\ast\!,c}
      + z\sqrt{\tfrac{\mathbf{R}_{i^\ast\!,c}(1-\mathbf{R}_{i^\ast\!,c})}{n_{i^\ast}}},
      \quad i^\ast = \argmax_{i \neq c} \mathbf{R}_{i,c}.
      \label{eq:p0}
\end{align}
The row-normalized confusion matrix $\mathbf{R}$ of $f$ is counted on a calibration split disjoint from the training set, over the active patches of Sec.~\ref{sec:patch_sequence} and not the full grid, which measures the rates on the patches the test actually reads. Its entry $\mathbf{R}_{i,c}$ is the fraction of those patches from class-$i$ images that $f$ assigns to $c$, estimated from $n_i$ patches.
The rate under $H_1^{(c)}$ is the diagonal entry of column $c$, while $H_0^{(c)}$ does not name which of the other classes the image belongs to, so the rate under it comes from the largest off-diagonal entry of the same column, raised by a margin of $z$ standard errors, with $z$ set in Sec.~\ref{sec:exp_details}. The raised value is the upper end of a one-sided confidence interval for that entry.

\paragraph{Stopping rule.}
With $p_1^{(c)}$ and $p_0^{(c)}$ fixed, deciding between the hypotheses from the indicators $Z_1^{(c)}, Z_2^{(c)}, \dots$ takes the form of a sequential probability ratio test~\cite{wald1945}. Unlike that test, we do not assume that the indicators are independent. The score of class $c$ starts at $S_0^{(c)} = 0$, and every patch adds one term to it,
\begin{equation}
    S_k^{(c)} = S_{k-1}^{(c)} +
    \begin{cases}
      \log\dfrac{p_1^{(c)}}{p_0^{(c)}}, & Z_k^{(c)} = 1,\\[6pt]
      \log\dfrac{1-p_1^{(c)}}{1-p_0^{(c)}}, & Z_k^{(c)} = 0,
    \end{cases}
    \label{eq:llr}
\end{equation}
where the added term is the log-likelihood ratio of the two hypotheses for one vote. A vote for $c$ raises $S^{(c)}$ because $p_1^{(c)} > p_0^{(c)}$, which holds for every class on this data, and a vote for any other class lowers it. The size of each step comes from the two counted rates, not from a tuned weight.
 
The $|\mathcal{C}|$ scores run concurrently, one per class. A union bound splits a target rate $\alpha$ evenly across the $|\mathcal{C}|$ tests and gives each class a budget $\alpha_c = \alpha/|\mathcal{C}|$. The sequential test converts that budget into a boundary,
\begin{equation}
    A = \log\frac{1}{\alpha_c}.
    \label{eq:boundary}
\end{equation}
The same boundary serves every class, and the target error rate $\alpha$ is set in Sec.~\ref{sec:exp_details}. Appendix~\ref{app:validity} proves that the per-class error rate is then at most $\alpha_c$ wherever the rule stops. This is what we mean by anytime-valid. The appendix also justifies both the equal split and the use of one boundary per task instead of one per class. The proof requires that, given the votes already cast, a patch of an image outside $c$ votes for $c$ with probability at most $p_0^{(c)}$. Appendix~\ref{app:verification} estimates this rate on the data and counts how often a wrong class reaches $A$.
 
Reading halts as soon as the highest of the $|\mathcal{C}|$ scores reaches the boundary. With $k^\ast$ denoting the number of patches read at that point, the class holding that score becomes the prediction,
\begin{equation}
\begin{aligned}
    k^\ast &= \min\bigl\{\, k : \max_{c} S_k^{(c)} \ge A \,\bigr\}, \\
    \hat{y} &= \argmax_{c} S_{k^\ast}^{(c)} .
\end{aligned}
\label{eq:stop}
\end{equation}
If no score reaches $A$ after all $T$ active patches are processed, we set $k^\ast = T$ and predict using the same $\argmax$ rule, a decision the bound above does not cover. Otherwise, the remaining $T - k^\ast$ patches are never evaluated by $f$. Each image therefore requires only $k^\ast$ forward passes instead of $T$. Fig.~\ref{fig:stopping} illustrates the score trajectories and the stopping point.
\section{Experiments and analysis}
\label{sec:experiment}
 
\subsection{Experimental setup}
\label{sec:experiments_setup}
 
\subsubsection{Dataset descriptions}
\label{sec:dataset}
\begin{figure}[t]
  \centering
   \includegraphics[width=0.8\linewidth]{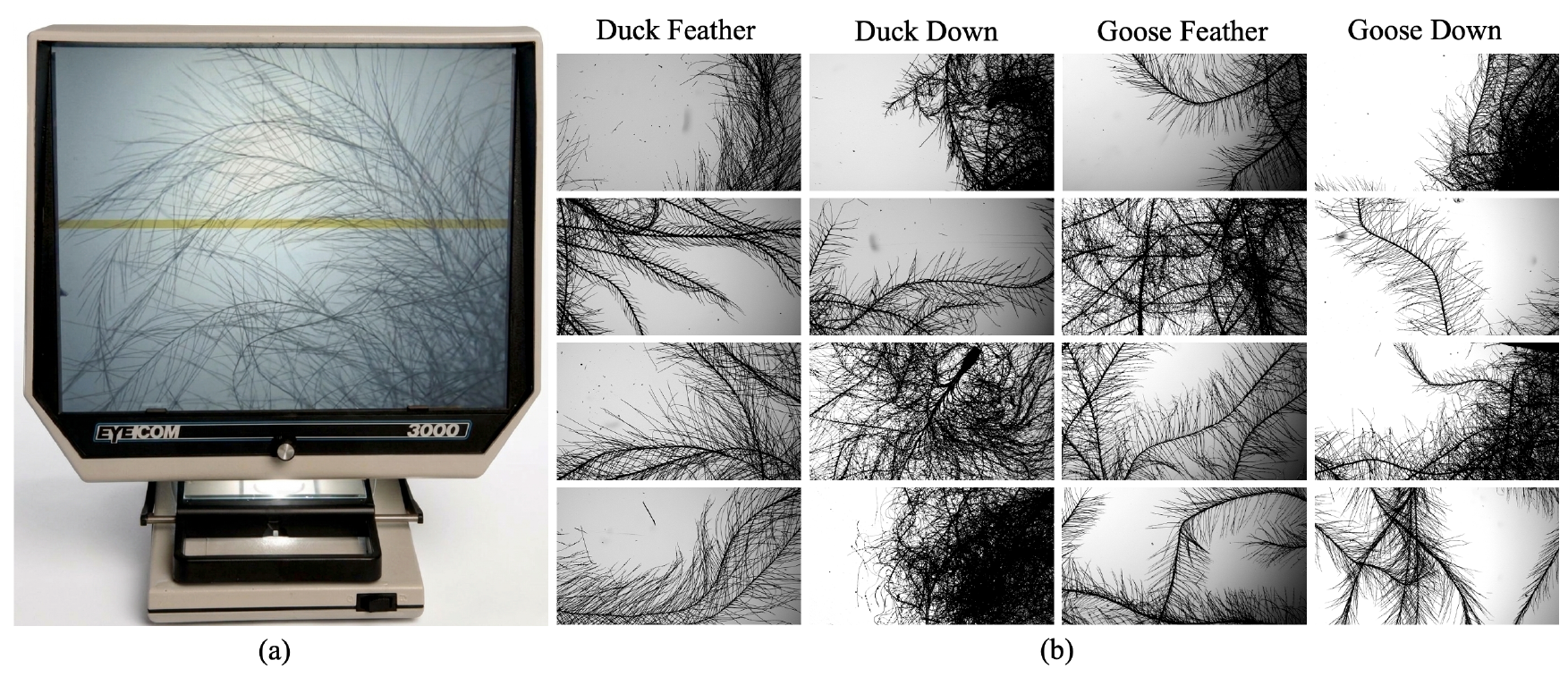}
\caption{\textbf{Dataset.} (a) The Eyecom-3000 inspection machine that produces the $1920 \times 1080$ images. (b) Random samples of the four classes, graded by industry inspectors under the microscope.}
   \label{fig:dataset}
   \vspace{-0.15in}
\end{figure}

The dataset is acquired with the inspection machine of Fig.~\ref{fig:dataset} (a), and every image is labeled by industry inspectors who grade it under the microscope by the procedure the standard prescribes~\cite{idfb2023}. Each label is therefore the inspection decision the system is built to reproduce. A total of $12{,}134$ microscopy images are collected, $5{,}030$ duck down, $5{,}017$ goose down, $1{,}055$ duck feather, and $1{,}032$ goose feather, as illustrated in Fig.~\ref{fig:dataset} (b), so the feather classes make up $17.2\%$ of the images. Each image is a distinct physical specimen, so the split is at the specimen level as well as the image level. A stratified split gives $8{,}493$ training, $1{,}214$ validation, $1{,}214$ calibration and $1{,}213$ test images, with the class proportions preserved in each. All methods share this split, and the test images take no part in fitting the classifier, in selecting hyperparameters, or in the calibration that supplies the two rates of Sec.~\ref{sec:sequential_stopping}.

\subsubsection{Experiment details}
\label{sec:exp_details}
\paragraph{Patch sequence and training.}
SEAS reads the image at $1920 \times 1080$ and cuts it into $256 \times 256$ patches on the grid of Sec.~\ref{sec:patch_sequence}, which gives $5 \times 8 = 40$ patches per image. The background threshold is $\tau_{\mathrm{bg}} = 1.2$, which leaves $27.86$ active patches per image on average. The per-patch classifier $f$ is SwinV2-Tiny (Sec.~\ref{sec:backbone}), trained on patches rather than on whole images. Training uses a class-weighted Focal Loss~\cite{lin2017focal, johnson2019survey}, an inverse-frequency sampler, and AdamW at $5 \times 10^{-5}$ on a cosine schedule for $30$ epochs. The same settings train every per-patch classifier of Sec.~\ref{sec:backbone}, and the methods of Sec.~\ref{sec:different_methods} share the split and the $30$-epoch budget.

\paragraph{Calibration.}
We count $p_1^{(c)}$ and $p_0^{(c)}$ on the active patches of the calibration split by Eqs.~(\ref{eq:p1})--(\ref{eq:p0}), and we add a margin to $p_0^{(c)}$ at $z = 1.645$, the conventional one-sided $95\%$ level.
 
\paragraph{Stopping boundary.}
We set the target error rate to $\alpha = 0.07$. Split evenly, it allows each class $\alpha_c = 1.75\%$, and Eq.~(\ref{eq:boundary}) turns that into the boundary $A = \log(1/\alpha_c) = 4.0456$. On $18$ of the $1{,}213$ test images, or $1.48\%$, no score reaches $A$ before the active patches are exhausted. These are decided by $\argmax_c S_T^{(c)}$.
 
\paragraph{Free parameters.}
The three values the rule leaves open are the background threshold $\tau_{\mathrm{bg}} = 1.2$, the margin level $z = 1.645$, and the target error rate $\alpha = 0.07$. Appendix~\ref{app:parameters} sweeps all three and states the splits they are selected on.
 
\paragraph{Metrics.}
We report accuracy (Acc), Macro F1 (M-F1) and Macro Recall (M-Recall) for quality, and FLOPs per image for cost. Where stopping rules and orderings are compared, we also report the worst-class error, the largest per-class rate at which a class is assigned to an image outside it. Eq.~(\ref{eq:boundary}) builds the boundary from $\alpha_c = 1.75\%$, so a configuration whose worst-class error exceeds $\alpha_c$ is not running at the target its own boundary was built from. A configuration at or below $\alpha_c$ meets the target on the test split, and the distance below it is a margin against a change of split. Appendix~\ref{app:variants} reports on how many of $20$ resplits each configuration keeps every class under $\alpha_c$.

\begin{figure}[t]
  \centering
   \includegraphics[width=\linewidth]{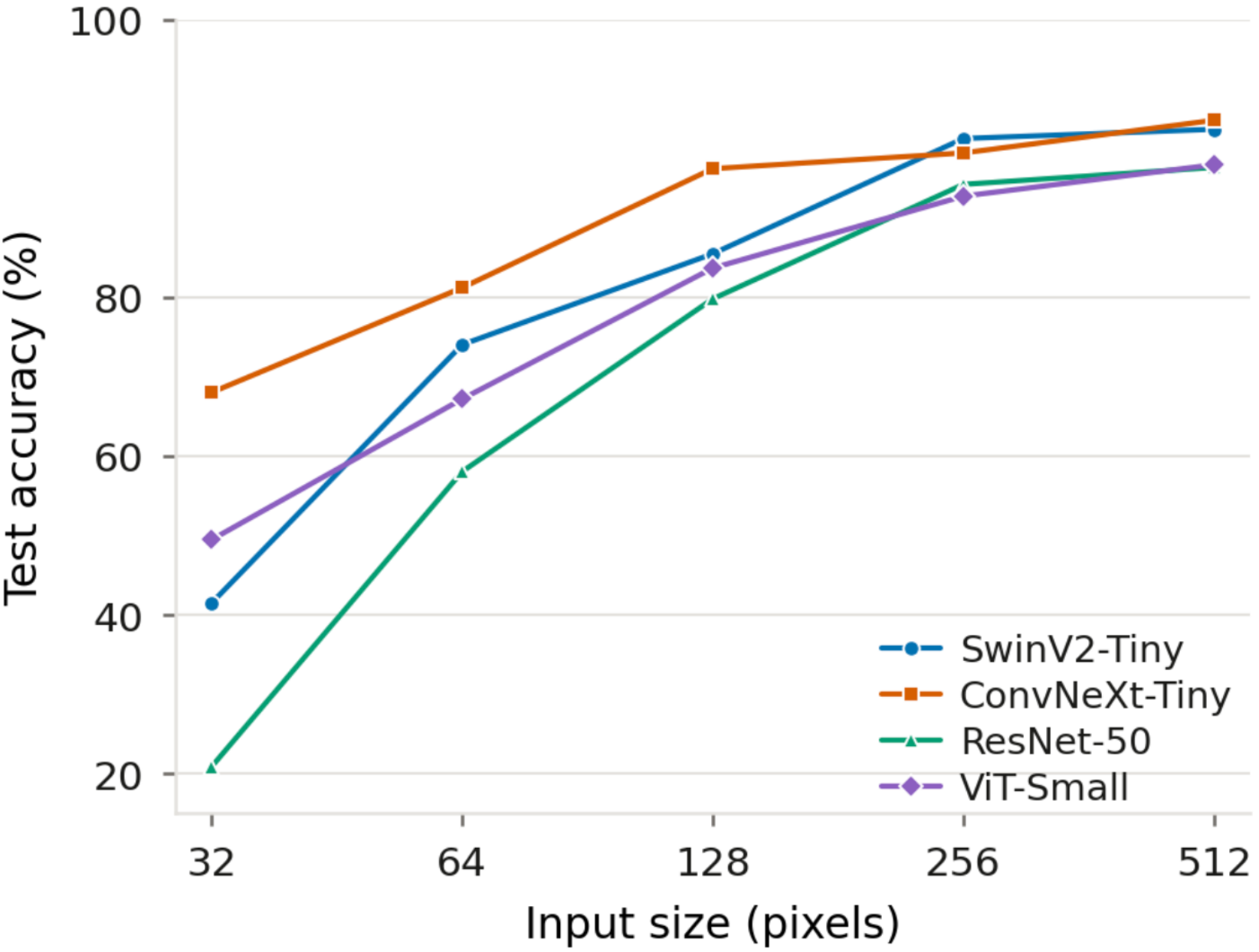}
\caption{\textbf{Resolution sensitivity.} Test accuracy of four backbones trained at five input sizes, with every other setting held fixed. All four rise steeply and converge as the input grows, so input size separates them more than architecture does, and the gain flattens at the large end.}
   \label{fig:resolution}
   \vspace{-0.1in}
\end{figure}

\begin{table*}[th]
\centering
\caption{\textbf{Comparison with complete methods.} Each competing method keeps the backbone, input size, and training protocol of its original publication, except that the single-pass backbones take a $256 \times 256$ input, and all share the training split and the number of epochs. IPS uses a ResNet-50 encoder on $256 \times 256$ patches, as in its CAMELYON16 experiments. The $\pm$ on each accuracy is the larger of its two distances to the ends of a $95\%$ bootstrap percentile interval over $2{,}000$ resamples. Best value in each row in bold.}
\label{tab:performance_comparison}
{\footnotesize
\setlength{\tabcolsep}{2pt}
\begin{tabular*}{\textwidth}{@{\extracolsep{\fill}}lccccccccc@{}}
\toprule
Metric & ViT-Small & ResNet-50 & ConvNeXt-Tiny & SwinV2-Tiny & HERBS & WS-DAN & NTS-Net & IPS & \textbf{SEAS} \\
\midrule
Acc (\%) $\uparrow$
  & 88.05\,{\tiny$\pm$1.82}
  & 89.61\,{\tiny$\pm$1.73}
  & 92.42\,{\tiny$\pm$1.57}
  & 92.83\,{\tiny$\pm$1.49}
  & 93.40\,{\tiny$\pm$1.40}
  & 93.65\,{\tiny$\pm$1.40}
  & 94.72\,{\tiny$\pm$1.32}
  & 94.97\,{\tiny$\pm$1.24}
  & \textbf{97.86}\,{\tiny$\pm$0.83} \\
M-F1 $\uparrow$
  & 0.838\,{\tiny$\pm$0.027}
  & 0.867\,{\tiny$\pm$0.024}
  & 0.894\,{\tiny$\pm$0.023}
  & 0.882\,{\tiny$\pm$0.025}
  & 0.903\,{\tiny$\pm$0.023}
  & 0.901\,{\tiny$\pm$0.023}
  & 0.922\,{\tiny$\pm$0.022}
  & 0.924\,{\tiny$\pm$0.021}
  & \textbf{0.962}\,{\tiny$\pm$0.015} \\
M-Recall $\uparrow$
  & 0.873\,{\tiny$\pm$0.026}
  & 0.899\,{\tiny$\pm$0.023}
  & 0.903\,{\tiny$\pm$0.025}
  & 0.862\,{\tiny$\pm$0.028}
  & 0.892\,{\tiny$\pm$0.026}
  & 0.901\,{\tiny$\pm$0.026}
  & 0.926\,{\tiny$\pm$0.022}
  & 0.922\,{\tiny$\pm$0.023}
  & \textbf{0.962}\,{\tiny$\pm$0.017} \\
FLOPs (G) $\downarrow$
  & 5.53 & 5.40 & 5.82 & \textbf{4.44} & 138.76 & 33.08 & 41.32 & 84.25 & 8.73 \\
\bottomrule
\end{tabular*}
}
\vspace{-0.1in}
\end{table*}

\subsection{Resolution sensitivity}
\label{sec:resolution}
 
Standard classification pipelines resize the input to a fixed size before any subsequent processing. We sweep that size over $32$, $64$, $128$, $256$, and $512$ pixels on a side. The $1920 \times 1080$ image is resized to each in turn and a backbone accepting that input is trained, with every other setting held at the values of Sec.~\ref{sec:experiments_setup}. The input size is therefore the only variable, and a smaller one reduces both the information available to the classifier and the computation it performs. Four backbones are swept independently: ResNet-50~\cite{resnet}, ConvNeXt-Tiny~\cite{ConvNeXt}, ViT-Small~\cite{ViT}, and SwinV2-Tiny~\cite{liu2022swin}.
 
Fig.~\ref{fig:resolution} reports the sweep. The four curves converge as the input size grows, and each rises steeply over the same range. Within this family, it is the input size rather than the architecture that separates the configurations. The gain also flattens. Over the full sweep the four backbones rise between $25.64$ and $69.82$~p.p., while the last doubling of the input size adds between $0.58$ and $2.06$~p.p. The cues that separate the classes span only a few pixels in the unresized image and do not survive the resize. A larger input size therefore recovers part of what the resize removed rather than all of it. Whether a larger backbone substitutes for it is taken up in Sec.~\ref{sec:cost}. SEAS instead leaves the image at $1920 \times 1080$ and reads patches cut from it. Sec.~\ref{sec:method_ablation} reports what that changes.
 
\subsection{Main results}
\label{sec:exp:main}

\subsubsection{Comparison with complete methods}
\label{sec:different_methods}

Table~\ref{tab:performance_comparison} compares SEAS against single-pass classifiers (ResNet-50~\cite{resnet}, ConvNeXt-Tiny~\cite{ConvNeXt}, ViT-Small~\cite{ViT}, SwinV2-Tiny~\cite{liu2022swin}), multi-region fine-grained recognition methods that locate and process discriminative parts (WS-DAN~\cite{hu2019see}, NTS-Net~\cite{yang2018learning}, HERBS~\cite{chou2023fine}), and a high-resolution patch-selection method (IPS~\cite{bergner2023iterative}). These methods retain the backbone, input size, and training protocol of their original publication, except that the single-pass classifiers take a $256 \times 256$ input, and all nine share the training split and the number of epochs.
 
The methods other than SEAS span $31.3\times$ in computation, from $4.44$ to $138.76$~GFLOPs, and $6.92$~p.p.\ in accuracy. The order by computation is not the order by accuracy. SwinV2-Tiny, at $4.44$~GFLOPs, reaches $92.83\%$, above the three methods that cost $5.40$ to $5.82$~GFLOPs, while HERBS, at $138.76$~GFLOPs, reaches $93.40\%$, below the three that cost $33.08$ to $84.25$~GFLOPs. Their bootstrap intervals overlap from one method to the next, so the table does not establish an order among them.
 
The gap between accuracy and Macro F1 runs from $2.52$ to $4.63$~p.p.\ across them, with Macro F1 lower in every case. Accuracy weights every image equally, while Macro F1 weights every class equally, so the gap widens as the error concentrates on the classes with the fewest images. It is $4.63$~p.p.\ at $4.44$~GFLOPs and $3.10$~p.p.\ at $138.76$~GFLOPs, and $4.25$~p.p.\ at $88.05\%$ and $2.57$~p.p.\ at $94.97\%$, so neither computation nor accuracy closes it. It is also present in all three groups of Table~\ref{tab:performance_comparison}, which vary the backbone, the region proposal, and the resolution at which patches are read.
 
The computation these methods use is the same for every image. SEAS instead reads until the evidence for one class reaches the level set by the target error rate, so an easy image is decided on fewer patches than a hard one. It reaches $97.86\%$ at $8.73$~GFLOPs, $2.89$~p.p.\ above the best competing method and $3.8\times$ to $15.9\times$ below the four that cost above $30$~GFLOPs. It is the only method whose interval is separated from all the others, and its gap is $1.66$~p.p., smaller than any in the table. Sec.~\ref{sec:method_ablation} shows which step of the method is responsible.

\begin{table}[t]
\centering
\caption{\textbf{Component ablation study.} Column 1 is the resized single-pass baseline, column 2 adds native-resolution patches, column 3 the filter and ordering, column 4 the stopping rule. Columns 2 and 3 assign the image the class of its most confident patch.}
\label{tab:ablation}
\footnotesize
\setlength{\tabcolsep}{3pt}
\begin{tabularx}{\columnwidth}{@{}>{\raggedright\arraybackslash}p{0.44\columnwidth}*{4}{Z}@{}}
\toprule
Component & 1 & 2 & 3 & \textbf{4} \\
\midrule
Grid patching        & --- & $\checkmark$ & $\checkmark$ & $\checkmark$ \\
Background filter + ordering & --- & --- & $\checkmark$ & $\checkmark$ \\
Sequential stopping  & --- & --- & --- & $\checkmark$ \\
\midrule
Acc (\%) $\uparrow$    & 92.83 & 95.88 & 96.87 & \textbf{97.86} \\
M-F1 $\uparrow$        & 0.8820 & 0.9282 & 0.9443 & \textbf{0.9624} \\
FLOPs (G) $\downarrow$ & \textbf{4.44} & 177.72 & 123.79 & 8.73 \\
\bottomrule
\end{tabularx}
\vspace{-0.1in}
\end{table}

\subsubsection{Component ablation}
\label{sec:method_ablation}
 
Table~\ref{tab:ablation} adds one component at a time. Native-resolution patches replace the resized input first, raising accuracy from $92.83\%$ to $95.88\%$, the largest single gain in the table, and this addition alone raises the cost, from $4.44$ to $177.72$~GFLOPs. The classifier sees the image at its native resolution, and label inheritance multiplies the training set by $M \cdot N$. These two effects cannot be separated, so the table measures grid patching as a single change. Nothing sequential is involved yet.
 
The background filter and the variance ordering come next, removing $30\%$ of the patches before any forward pass. The cost falls to $123.79$~GFLOPs and accuracy reaches $96.87\%$. The stopping rule then cuts the cost a further $14.2\times$, to $8.73$~GFLOPs, and accuracy reaches $97.86\%$. Each step adds $0.99$~p.p., and the method ends at twice the cost of the resized baseline rather than 40 times. The ordering decides which patches are read first, and the stopping rule replaces the most confident patch with the accumulated votes of Eq.~(\ref{eq:llr}) and sets when to stop reading. Table~\ref{tab:component_substitution} varies that condition alone. Between them they remove $95\%$ of what grid patching cost and raise accuracy by $1.98$~p.p., so the evidence that grid patching added was concentrated in a small part of what it read.

\begin{table}[t]
\centering
\caption{\textbf{Stopping criterion.} All three rules read the same patch sequence, accumulate the same score by Eq.~(\ref{eq:llr}), and predict $\argmax_c S_k^{(c)}$; they differ only in when they stop. Worst err is the worst-class error, the largest per-class false-positive rate in \%, against a target of $\alpha_c = 1.75\%$.}
\label{tab:component_substitution}
\footnotesize
\setlength{\tabcolsep}{3pt}
\begin{tabular*}{\columnwidth}{@{\extracolsep{\fill}}lccc@{}}
\toprule
Criterion & Acc (\%)\,$\uparrow$ & FLOPs (G)\,$\downarrow$ & Worst err\,$\downarrow$ \\
\midrule
Budget, $K{=}2$   & 96.21 & 8.83 & 2.11 \\
Patience, $m{=}2$ & 97.03 & 8.97 & 1.55 \\
\textbf{SEAS} & \textbf{97.86} & 8.73 & \textbf{0.99} \\
\bottomrule
\end{tabular*}
\vspace{-0.1in}
\end{table}
 
\subsubsection{Stopping criterion}
\label{sec:exp:stopping}
 
Table~\ref{tab:component_substitution} isolates the condition on which reading stops. All three rules read the same patch sequence, accumulate the same score by Eq.~(\ref{eq:llr}), and predict $\argmax_c S_k^{(c)}$. Budget stops after a fixed number $K$ of patches, so its stopping decision reads none of that score. Patience stops once $\argmax_c S_k^{(c)}$ has held for $m$ consecutive patches, so it reads the order of the scores but not their size. SEAS stops once a score reaches $A$, so it reads their size as well, and Eq.~(\ref{eq:boundary}) fixes that level from $\alpha_c$. $K$ and $m$ are patch counts, and no error rate maps to either parameter, so we set them to match the three costs to within $0.24$~GFLOPs and compare on accuracy.
 
Accuracy rises with how much of the score the rule reads, from $96.21\%$ for Budget to $97.03\%$ for Patience and $97.86\%$ for SEAS. The worst-class error of Sec.~\ref{sec:exp_details} is compared against $\alpha_c = 1.75\%$, the rate the boundary itself was computed from. Budget is over it at $2.11\%$, so it cannot be run at this target at all. Patience and SEAS are both under it, and we select between them on accuracy. SEAS also holds the larger margin, with a worst-class error of $0.99\%$ against $1.55\%$, and margin is what holds the target across a change of split. These are measured rates, and Appendix~\ref{app:verification} checks them against the conditions the bound assumes.

\begin{table}[!t]
\centering
\caption{\textbf{Backbone generalizability.} Accuracy in \% as a single-pass classifier on the resized image (Standard) and as the per-patch classifier inside SEAS. Patches is the average number read per image under SEAS, and Patch acc is how often one patch is classified correctly, averaged over the four classes on the calibration split.}
\label{tab:backbone_generalizability}
\footnotesize
\setlength{\tabcolsep}{3pt}
\begin{tabularx}{\columnwidth}{@{}>{\raggedright\arraybackslash}p{0.28\columnwidth}*{4}{Z}@{}}
\toprule
Backbone & Standard & SEAS & Patches & Patch acc \\
\midrule
ResNet-50     & 89.61 & 89.69 & 2.75 & 0.869 \\
ViT-Small     & 88.05 & 94.48 & 2.32 & 0.900 \\
ConvNeXt-Tiny & 92.42 & 95.14 & 2.22 & 0.914 \\
\textbf{SwinV2-Tiny} & \textbf{92.83} & \textbf{97.86} & \textbf{1.97} & \textbf{0.944} \\
\bottomrule
\end{tabularx}
\vspace{-0.1in}
\end{table}

\subsubsection{Comparison of backbone architectures}
\label{sec:backbone}
 
SEAS is defined on the outputs of the per-patch classifier $f$ rather than on its internals, so any classifier that takes a $256 \times 256$ patch and returns a posterior can be substituted for $f$. Table~\ref{tab:backbone_generalizability} substitutes three, holding the patch grid, the ordering, the calibration split, and $\alpha$ fixed. Standard trains the architecture on the resized image and reads it once, and SEAS trains the same architecture on patches and reads as many as the rule asks for. The two are separate runs on the same split and schedule.
 
Every backbone rises inside SEAS, by $0.08$~p.p.\ for ResNet-50 and by as much as $6.43$~p.p.\ for ViT-Small. The order changes with it. ViT-Small is below ResNet-50 on the resized image and above it inside SEAS, so what a backbone reaches after a resize does not say what it will reach inside SEAS, but Patch acc does. It is how often $f$ classifies a single patch correctly, and it puts the four in exactly the order of the SEAS column.
 
Patch acc sets the cost as well. Eq.~(\ref{eq:llr}) turns it into the increment each vote adds, so a backbone that is right more often on one patch moves the score further at every step and reaches $A$ on fewer patches. Patch acc and Patches run opposite to each other on all four rows, from SwinV2-Tiny at $0.944$ and $1.97$ down to ResNet-50 at $0.869$ and $2.75$. One property of the classifier therefore governs both what the pipeline reaches and what it costs. SwinV2-Tiny has the highest patch accuracy, and it is the per-patch classifier used throughout.

\begin{figure}[t]
  \centering
   \includegraphics[width=\linewidth]{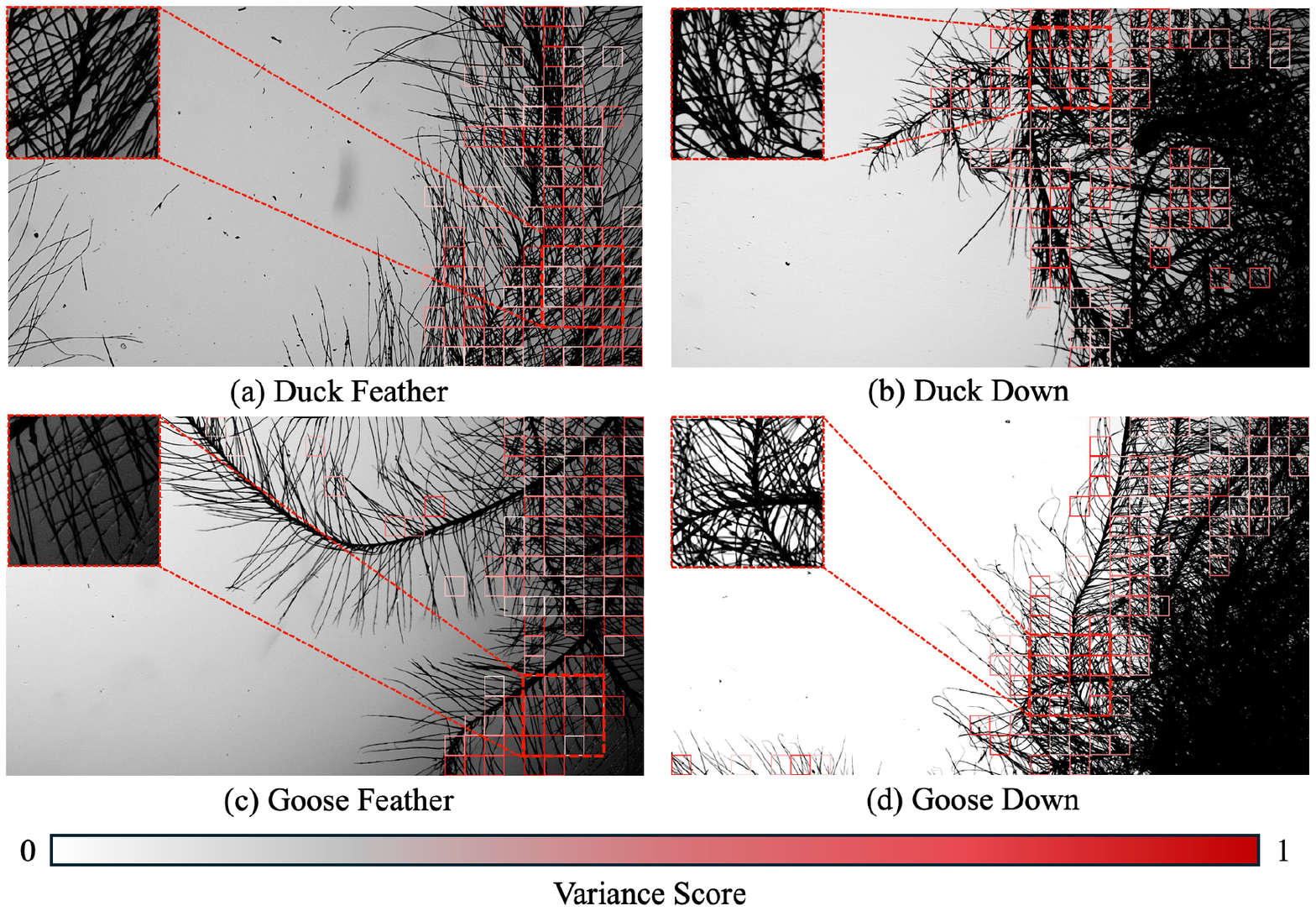}
\caption{\textbf{Variance-ordered patch evidence,} one image per class. Box color encodes the standard deviation of the patch pixel intensities, and deeper red enters the sequence first. Insets magnify a high-variance patch at native resolution.}
   \label{fig:visualization}
   \vspace{-0.1in}
\end{figure}
 
\subsection{Analysis}
\label{sec:analysis}
 
\subsubsection{Inference visualization}
\label{sec:visualization}
 
Fig.~\ref{fig:visualization} overlays the variance score on one representative image per class. The high-variance patches fall on fibrous regions and not on the homogeneous background, which is consistent with the $30\%$ of candidate patches that the background filter removes before any forward pass. The insets show that the patches at the top of the ranking contain the dense fiber and node structures used for species identification. The ordering therefore places informative evidence at the front of the sequence, which is what permits termination within a small number of patches per image. A high variance score is not by itself a claim about class content, and what separates the two is the reversal of Sec.~\ref{sec:exp:ordering}. Reading the same patches in the opposite order costs $15.91$~p.p.\ in accuracy, so the score orders patches by how much they carry about the class and not only by how textured they are.
 
\subsubsection{Ordering criterion}
\label{sec:exp:ordering}
 
\begin{table}[!t]
\centering
\caption{\textbf{Ordering criterion.} Only the reading order changes. Worst err is the worst-class error, the largest per-class false-positive rate in \%, against a target of $\alpha_c = 1.75\%$.}
\label{tab:ordering}
\footnotesize
\setlength{\tabcolsep}{3pt}
\begin{tabular*}{\columnwidth}{@{\extracolsep{\fill}}lccc@{}}
\toprule
Ordering & Acc (\%)\,$\uparrow$ & FLOPs (G)\,$\downarrow$ & Worst err\,$\downarrow$ \\
\midrule
Ascending variance & 81.95 & 14.81 & 9.20 \\
Sobel magnitude & 97.53 & 8.79 & 1.08 \\
Laplacian response & 97.53 & 8.86 & \textbf{0.90} \\
\textbf{Descending variance} & \textbf{97.86} & \textbf{8.73} & 0.99 \\
\bottomrule
\end{tabular*}
\vspace{-0.1in}
\end{table}

Table~\ref{tab:ordering} changes the reading order and nothing else. Reading the least textured patches first drops accuracy to $81.95\%$ and raises the worst-class error to $9.20\%$, more than five times the target. The reason is where the rule stops. $p_0^{(c)}$ is counted as an average over the whole sequence, and ascending order places the least informative patches exactly at the positions the rule reads, so the rate there is worse than the average the boundary was built from. Descending order reverses that placement, and the worst-class error is $0.99\%$.
 
The other three orderings all put textured patches first and differ only in the statistic that ranks them. Intensity variance, the Sobel magnitude~\cite{duda1973pattern}, and the Laplacian response~\cite{marr1980theory} each respond to local high-frequency content. All three hold the target of Sec.~\ref{sec:exp_details}, and their accuracies fall within $0.33$~p.p.\ of one another. The rule requires only that informative patches come first, and the three orderings meet that requirement.
 
The target does not separate them, so the selection rests on accuracy and cost. Intensity variance reaches the highest accuracy and adds no computation, since the background filter of Sec.~\ref{sec:patch_sequence} already computes $\sigma$ for every candidate patch while the Sobel magnitude and the Laplacian response each require a second pass over the same pixels.
 
\subsubsection{Computational cost analysis}
\label{sec:cost}

\begin{table}[!t]
\centering
\caption{\textbf{SwinV2 scales.} Standard models resize to $256$. SEAS uses the Tiny backbone.}
\label{tab:cost_exp}
\footnotesize
\setlength{\tabcolsep}{4pt}
\begin{tabularx}{\columnwidth}{@{}>{\raggedright\arraybackslash}p{0.34\columnwidth}*{3}{Z}@{}}
\toprule
Model & Params (M)\,$\downarrow$ & FLOPs (G)\,$\downarrow$ & Acc (\%)\,$\uparrow$ \\
\midrule
SwinV2-Tiny  & 27.58  &  4.44 & 92.83 \\
SwinV2-Small & 48.96  &  8.64 & 93.24 \\
SwinV2-Base  & 86.90  & 15.24 & 93.82 \\
\midrule
\textbf{SEAS (Tiny)} & 27.58 & 8.73 & \textbf{97.86} \\
\bottomrule
\end{tabularx}
\vspace{-0.1in}
\end{table}
 
Sec.~\ref{sec:backbone} showed that SEAS attaches to any per-patch classifier. This subsection asks whether a larger classifier does the same work instead. Table~\ref{tab:cost_exp} trains three SwinV2 scales on the same split and protocol. Accuracy increases with model size. SwinV2-Base carries $3.2\times$ the parameters of Tiny and $3.4\times$ its cost, and is $0.99$~p.p.\ above it. This is consistent with Sec.~\ref{sec:resolution}, which places the limit at the input rather than at the architecture.
 
SEAS adds computation at the reading step instead. It keeps the Tiny backbone, adds $4.29$~GFLOPs to it, and is $5.03$~p.p.\ higher, whereas scaling that backbone to Base adds $10.80$~GFLOPs and $59.32$~M parameters for $0.99$~p.p. Over the range these two changes cover, the accuracy gained per GFLOP is therefore about $13$ times higher for the reading step than for the increase in backbone capacity. At matched cost the comparison is the same. SEAS runs at $8.73$~GFLOPs against SwinV2-Small at $8.64$~GFLOPs and is $4.62$~p.p.\ above it with $21.4$~M fewer parameters, and SwinV2-Base, at $1.7\times$ the cost and $3.2\times$ the parameters, is still $4.04$~p.p.\ below. What raises accuracy on this task is not the capacity of the classifier but how much of the image reaches it, and the per-patch classifier of Sec.~\ref{sec:exp_details} is the Tiny scale for that reason.
\section{Conclusion}
\label{sec:conclusion}
 
We presented SEAS, a native-resolution classification framework for microscopic images of waterfowl down and feather. SEAS preserves fine-grained visual evidence by processing native-resolution patches and reduces computation by reading informative patches first and stopping once sufficient evidence is accumulated. The stopping boundary is determined directly from a target error rate, allowing the number of evaluated patches to adapt to each image.
SEAS achieves $97.86\%$ accuracy at $8.73$~GFLOPs per image, compared with $92.83\%$ for the same backbone on a resized input. It reduces the cost of exhaustive native-resolution inference from $177.72$ to $8.73$~GFLOPs while evaluating only $1.97$ patches per image on average. These results show that preserving image resolution and selectively acquiring evidence can provide both accurate and efficient fine-grained microscopy classification.

\paragraph{Acknowledgments.} 
This work was supported by the Institute of Information \& Communications Technology Planning \& Evaluation (IITP)-Innovative Human Resource Development for Local Intellectualization program grant (IITP-2026-RS-2022-00156360) and the National Research Foundation of Korea (NRF) grant (RS-2026-25499083), both funded by the Korea government (MSIT).

{
  \small
  \bibliographystyle{ieeenat_fullname}
  \bibliography{main}
}

\clearpage
\maketitlesupplementary
\appendix
\section{Validity of the stopping rule}
\label{app:validity}

Sec.~\ref{sec:sequential_stopping} states that the stopping rule assigns a class to an image outside that class at a rate of at most $\alpha_c$, and that the rate holds at whatever patch it stops on. This section derives that claim.

We follow the rule itself, one patch at a time. The derivation runs to Sec.~\ref{app:assumptions}, which states what it assumes. Sec.~\ref{app:verification} and Sec.~\ref{app:variants} then leave the derivation and report what the calibration and test splits give.

\subsection{The score as a product}
\label{app:setup}

What follows is the test for a single class $c$. The stopping rule runs $|\mathcal{C}|$ of these at once on the same patch sequence, one per class, and Sec.~\ref{app:union} composes them.

\paragraph{The score.}
Patches arrive in the variance order of Sec.~\ref{sec:patch_sequence}. Patch $k$ either votes for $c$ or it does not, and we write $Z_k^{(c)} = 1$ or $0$ for the two cases. The score starts at $S_0^{(c)} = 0$, and each patch adds one of two fixed amounts,
\begin{equation}
    S_k^{(c)} = S_{k-1}^{(c)} +
    \begin{cases}
      \log\dfrac{p_1^{(c)}}{p_0^{(c)}}, & Z_k^{(c)} = 1,\\[6pt]
      \log\dfrac{1-p_1^{(c)}}{1-p_0^{(c)}}, & Z_k^{(c)} = 0,
    \end{cases}
    \label{eq:app:llr}
\end{equation}
and the stopping rule declares $c$ at the first $k$ with $S_k^{(c)} \geq A$, the boundary Eq.~(\ref{eq:boundary}) sets.

The two amounts have opposite signs whenever $p_1^{(c)} > p_0^{(c)}$. The first ratio is then larger than one and its logarithm positive, while $1 - p_1^{(c)} < 1 - p_0^{(c)}$ makes the second ratio smaller than one and its logarithm negative. A vote for $c$ therefore raises the score and a vote for any other class lowers it, and how far it moves in either direction is fixed once the two rates are set.

\paragraph{The two rates.}
$p_1^{(c)}$ is how often a patch of a class-$c$ image votes for $c$, and $p_0^{(c)}$ is how often a patch of some other class does. Both are estimated on the calibration split. Let $\mathbf{R}$ be the row-normalized confusion matrix of the per-patch classifier over the active patches of that split, so that $\mathbf{R}_{i,c}$ is the fraction of those patches from class-$i$ images that it assigns to $c$, estimated from $n_i$ patches.

In $\mathbf{R}$ the two rates are the diagonal entry of column $c$ and its largest off-diagonal entry,
\begin{equation}
    p_1^{(c)} = \mathbf{R}_{c,c},
    \qquad
    p_0^{(c)} = \mathbf{R}_{i^\ast\!,c}
      + z\sqrt{\frac{\mathbf{R}_{i^\ast\!,c}\bigl(1-\mathbf{R}_{i^\ast\!,c}\bigr)}{n_{i^\ast}}},
    \label{eq:app:p0}
\end{equation}
with $i^\ast = \argmax_{i \neq c} \mathbf{R}_{i,c}$ indexing that off-diagonal entry. The rule does not identify which of the other classes an image belongs to, so $p_0^{(c)}$ is taken over the worst competing class and then raised by $z$ standard errors to the upper end of a one-sided confidence interval. Appendix~\ref{app:Rtable} reports $\mathbf{R}$ and the two rates it produces for this system, and $p_1^{(c)} > p_0^{(c)}$ holds there for every class.

\paragraph{The product form.}
The argument does not use $S_k^{(c)}$ directly. Define
\begin{equation}
    \Lambda_k^{(c)} = \exp S_k^{(c)} .
    \label{eq:app:lambda}
\end{equation}
The score takes negative values and $\Lambda_k^{(c)}$ does not, and the argument below requires a process that stays non-negative.

A sum of logarithms also becomes a product, so instead of adding to a sum each patch multiplies $\Lambda_k^{(c)}$ by one of two fixed factors,
\begin{equation}
    \frac{\Lambda_k^{(c)}}{\Lambda_{k-1}^{(c)}} =
    \begin{cases}
      \dfrac{p_1^{(c)}}{p_0^{(c)}}, & Z_k^{(c)} = 1,\\[8pt]
      \dfrac{1-p_1^{(c)}}{1-p_0^{(c)}}, & Z_k^{(c)} = 0 .
    \end{cases}
    \label{eq:app:factor}
\end{equation}
The process starts at $\Lambda_0^{(c)} = 1$, and the score reaching $A$ is now the product reaching $e^{A}$.

\subsection{The increment from one patch}
\label{app:increment}

The stopping rule declares $c$ when $\Lambda_k^{(c)}$ reaches $e^{A}$, so the error to be bounded is the product reaching that level on an image that does not belong to $c$. Whether any level bounds that error depends on how the product behaves on those images, and the question is therefore whether it grows in expectation on them.

$H_0^{(c)}$ is the null hypothesis of Sec.~\ref{sec:sequential_stopping}, that the image belongs to one of the other $|\mathcal{C}|-1$ classes rather than to $c$, and every expectation below is taken under it.

\paragraph{The conditioning.}
At patch $k$, everything the first $k-1$ patches have already determined is held fixed. That is the votes so far, the score they produced, and which patch the ordering places next. We write $\mathcal{F}_{k-1}$ for it.

$\mathcal{F}_{k-1}$ does not include the vote of patch $k$. Conditioning on it states that the rule reads the sequence in order and decides without access to what follows.

\paragraph{The expected factor.}
Given $\mathcal{F}_{k-1}$, the two factors in Eq.~(\ref{eq:app:factor}) are constants, since $p_1^{(c)}$ and $p_0^{(c)}$ were fixed once on the calibration split. The vote is the only quantity that remains random. Write
\begin{equation}
    q_k^{(c)} = \Pr\bigl[Z_k^{(c)} = 1 \mid \mathcal{F}_{k-1},\, H_0^{(c)}\bigr]
    \label{eq:app:qk}
\end{equation}
for the rate at which the $k$-th patch of an image outside $c$ votes for $c$.

$q_k^{(c)}$ is a property of the data rather than a value the system sets, and the argument turns on how it compares with $p_0^{(c)}$. The ordering makes the $k$-th patch systematically different from the first, so this rate is a function of position and the subscript $k$ records that dependence.

A variable taking two values has conditional expectation equal to each value weighted by its probability, so
\begin{equation}
    \mathbb{E}\!\left[\frac{\Lambda_k^{(c)}}{\Lambda_{k-1}^{(c)}} \,\middle|\, \mathcal{F}_{k-1}, H_0^{(c)}\right]
    = q_k^{(c)}\frac{p_1^{(c)}}{p_0^{(c)}} + \bigl(1-q_k^{(c)}\bigr)\frac{1-p_1^{(c)}}{1-p_0^{(c)}} .
    \label{eq:app:increment}
\end{equation}
The two occurrences of $q_k^{(c)}$ carry the probabilities and the two ratios carry the values, so the right-hand side compares the rate at which the data votes for $c$ with the rate the test was calibrated with.

\paragraph{The condition on the data.}
With $p_1^{(c)}$ and $p_0^{(c)}$ fixed, that right-hand side depends only on $q$. Dropping the superscripts, it is $g(q) = qa + (1-q)b$ with $a = p_1/p_0$ and $b = (1-p_1)/(1-p_0)$, a straight line in $q$ with slope $a - b$.

The inequality $p_1 > p_0$ of Sec.~\ref{app:setup} fixes the direction of the line. It places $a$ above one and $b$ below, so the slope is positive and $g$ increases with $q$. A class with the reverse ordering would give a decreasing line, and the condition below would reverse with it.

At $q = p_0$ the value of $g$ follows directly, since each factor cancels the denominator of its ratio,
\begin{equation}
    g\bigl(p_0\bigr) = p_0\,\frac{p_1}{p_0} + \bigl(1-p_0\bigr)\frac{1-p_1}{1-p_0} = p_1 + \bigl(1-p_1\bigr) = 1 ,
    \label{eq:app:identity}
\end{equation}
which is the statement that a likelihood ratio has mean one under the distribution in its denominator.

A line that increases and passes through $1$ at $q = p_0$ is at most $1$ exactly when $q$ is at most $p_0$. The factor therefore does not grow in expectation precisely when
\begin{equation}
    q_k^{(c)} \leq p_0^{(c)} .
    \label{eq:app:condition}
\end{equation}

Eq.~(\ref{eq:app:condition}) constrains $q_k^{(c)}$ and $p_0^{(c)}$ and does not contain $p_1^{(c)}$. Eq.~(\ref{eq:app:identity}) returns one whatever $p_1^{(c)}$ is, so the value of $q$ at which the expected factor reaches one stays at $p_0^{(c)}$ however $p_1^{(c)}$ is set. Lowering $p_1^{(c)}$ by a safety margin would therefore leave the condition where it stands and would only shorten the step a vote adds in Eq.~(\ref{eq:app:llr}), which is why Eq.~(\ref{eq:app:p0}) places a margin on $p_0^{(c)}$ alone.

\subsection{The error-rate bound}
\label{app:bound}

\begin{proposition}
\label{prop:bound}
Fix a class $c$ and let $A = \log(1/\alpha_c)$. Assume $p_1^{(c)} > p_0^{(c)}$ and $q_k^{(c)} \leq p_0^{(c)}$ at every position $k$ and for every $\mathcal{F}_{k-1}$. Under $H_0^{(c)}$ the stopping rule of Sec.~\ref{sec:sequential_stopping} then declares $c$ with probability at most $\alpha_c$, and the bound holds at whatever patch the rule stops on rather than at a number of patches fixed in advance.
\end{proposition}

The rest of this subsection proves it.

\paragraph{The supermartingale.}
Suppose Eq.~(\ref{eq:app:condition}) holds at every $k$. The first $k-1$ patches determine $\Lambda_{k-1}^{(c)}$, so it is a constant given $\mathcal{F}_{k-1}$ and comes out of the expectation,
\begin{equation}
\begin{aligned}
    \mathbb{E}\bigl[\Lambda_k^{(c)} \mid \mathcal{F}_{k-1}, H_0^{(c)}\bigr]
    &= \Lambda_{k-1}^{(c)}\,\mathbb{E}\!\left[\frac{\Lambda_k^{(c)}}{\Lambda_{k-1}^{(c)}} \,\middle|\, \mathcal{F}_{k-1}, H_0^{(c)}\right] \\
    &\leq \Lambda_{k-1}^{(c)} .
\end{aligned}
\label{eq:app:supermartingale}
\end{equation}
The process therefore starts at $1$, never goes below zero, and never grows in expectation, so it is a non-negative supermartingale.

\paragraph{Optional stopping.}
Such a process assigns probability at most $e^{-A}$ to the paths that ever exceed $e^{A}$. Let $\tau$ be the first patch at which $\Lambda_k^{(c)}$ reaches $e^{A}$, and let $\tau = \infty$ if it never does.

Because $S_k^{(c)} \geq A$ and $\Lambda_k^{(c)} \geq e^{A}$ are the same event, declaring $c$ wrongly is the event $\{\tau \leq T\}$, where $T$ is the number of active patches the image has.

Fix $n$ and stop the process at $\tau \wedge n = \min(\tau, n)$. That is a stopping time bounded by $n$, so optional stopping applies to Eq.~(\ref{eq:app:supermartingale}) and the stopped mean is at most the starting value,
\begin{equation}
    \mathbb{E}\bigl[\Lambda_{\tau \wedge n}^{(c)}\bigr] \leq \Lambda_0^{(c)} = 1 .
    \label{eq:app:stopped}
\end{equation}

The same quantity is bounded from below by $e^{A}\,\mathbf{1}[\tau \leq n]$. On $\{\tau \leq n\}$ the process was stopped on reaching the level, so $\Lambda_{\tau \wedge n}^{(c)} \geq e^{A}$, and elsewhere the bound reads zero and non-negativity supplies it. Taking expectations of both sides and combining with Eq.~(\ref{eq:app:stopped}) gives
\begin{equation}
    e^{A}\Pr[\tau \leq n] \;\leq\; \mathbb{E}\bigl[\Lambda_{\tau \wedge n}^{(c)}\bigr] \;\leq\; 1 .
    \label{eq:app:twosided}
\end{equation}
Setting $n = T$ and dividing by $e^{A}$,
\begin{equation}
    \Pr\Bigl[\max_{k \leq T} S_k^{(c)} \geq A \,\Big|\, H_0^{(c)}\Bigr] \;\leq\; e^{-A} ,
    \label{eq:app:ville}
\end{equation}
and with $A = \log(1/\alpha_c)$ the right-hand side is $\alpha_c$.

\paragraph{Ville's inequality.}
Eq.~(\ref{eq:app:ville}) is Ville's inequality~\cite{ville1939} in its supermartingale form, and the bounds above show what it rests on. A process that starts at $1$ and does not grow in expectation has mean at most $1$ at every step. Each path that reaches $e^{A}$ contributes at least $e^{A}$ to that mean and the rest contribute at least zero, so at most a fraction $e^{-A}$ of the paths reach it.

\paragraph{Validity at any stopping point.}
The maximum inside the probability allows the bound to hold wherever the rule stops. It runs over every active patch the image has, so no part of the argument requires that number to be fixed in advance.

A test built for a fixed number of observations does not have that property. Stopping such a test once its statistic reaches a favorable value inflates its error rate, and the maximum in Eq.~(\ref{eq:app:ville}) is what removes the effect.

\subsection{Composition across classes}
\label{app:union}

The $|\mathcal{C}|$ tests read the same patch sequence and are not independent of one another. A patch casts one vote, so it raises the score of the class it names and lowers the scores of the rest. A union bound requires no assumption on the dependence between the tests.

If class $c$ is allowed a share $\alpha_c$ and Eq.~(\ref{eq:app:ville}) bounds its test under its own null by that share, the probability that any of the $|\mathcal{C}|$ tests declares its class on an image outside it is at most the sum of the shares,
\begin{equation}
    \sum_{c \in \mathcal{C}} \alpha_c \;\leq\; \alpha ,
    \label{eq:app:union}
\end{equation}
the rate the operator specifies.

The union bound constrains only that sum, so how the budget is divided among the classes is a choice. Every class receives the same share, $\alpha_c = \alpha/|\mathcal{C}|$. Eq.~(\ref{eq:boundary}) sets $A = \log(1/\alpha_c)$ and depends on the class only through $\alpha_c$, so equal shares produce one boundary for all of them and the rule carries one number rather than $|\mathcal{C}|$.

An unequal split also satisfies Eq.~(\ref{eq:app:union}) and would give one boundary per class. It requires a ranking of the classes, since some would then be held to a tighter rate than others, and the target of Sec.~\ref{sec:exp_details} is stated once for the system rather than per class. Equal shares are the division that requires no such ranking.

\subsection{What the derivation assumes}
\label{app:assumptions}

The derivation above reaches the bound from the two rates of Eq.~(\ref{eq:app:p0}) once (ii) below is granted. This section lists the three statements involved, and Sec.~\ref{app:verification} measures each of them on data. Statement (ii) concerns every position and every $\mathcal{F}_{k-1}$, and Sec.~\ref{app:verification} estimates it within groups of images that share the position and the number of votes already cast for $c$. Each of the three concerns the per-patch classifier and the patches it reads rather than a step in the derivation.

\paragraph{(i) The vote is Bernoulli.}
Eq.~(\ref{eq:app:llr}) is a likelihood ratio for a binary observation, which requires the per-patch output to be reduced to a single indicator. What that reduction costs is reported in Sec.~\ref{app:verification}.

\paragraph{(ii) The competing rate stays under the calibrated bound.}
At every position $k$, the rate at which a patch of an image outside $c$ votes for $c$ is at most the value the calibration assigns to that rate. That is Eq.~(\ref{eq:app:condition}), $q_k^{(c)} \leq p_0^{(c)}$. Eq.~(\ref{eq:app:p0}) estimates the worst competing rate on the calibration split and raises it by a one-sided margin. Two differences separate that estimate from the rate the condition constrains. $\mathbf{R}_{i^\ast\!,c}$ is estimated from finitely many patches, and it averages over positions whereas $q_k^{(c)}$ is a rate at position $k$. The margin is the only term that covers either, so the condition itself is estimated there.

\paragraph{(iii) Dependence between votes.}
Eq.~(\ref{eq:app:increment}) conditions on $\mathcal{F}_{k-1}$, so the vote of patch $k$ may depend on the votes before it, and the derivation does not assume independence. Patches of one image share illumination and surface conditions, so the dependence between their votes is measured in Sec.~\ref{app:verification}.

\paragraph{What the bound covers.}
Eq.~(\ref{eq:app:ville}) does not cover every image. Images whose active patches are exhausted without any test reaching $A$ fall outside it, and Sec.~\ref{sec:exp_details} reports how often that occurs and how those images are decided, while Appendix~\ref{app:errors} reports how they are classified.

\subsection{Measuring the three statements}
\label{app:verification}

Each statement of Sec.~\ref{app:assumptions} is measured below, in the order it is stated there. Any claim across splits rests on $20$ stratified resplits of the calibration and validation sets. Each is drawn with the same class proportions and the same sizes as the division of Sec.~\ref{sec:dataset}, and the test split is not resampled into any of them.

\paragraph{(i) The vote is Bernoulli.}
Eq.~(\ref{eq:app:llr}) is a likelihood ratio for a binary observation, so reducing each patch posterior to its $\argmax$ is what the bound of Sec.~\ref{app:bound} is built on rather than a choice made for accuracy. The reduction discards the magnitude of each confidence, and a rule that retains those magnitudes reads them either through their largest value over the patches or through their mean. We write \emph{posterior aggregation} for the pair, since Eq.~(\ref{eq:app:llr}) separates them from the vote rather than from each other. Sec.~\ref{sec:sequential_stopping}, Sec.~\ref{sec:method_ablation} and Table~\ref{tab:ablation} all set posterior aggregation against the vote. Table~\ref{tab:app:aggregation} runs both over the patches the stopping rule selects, so all three rows read the same images at the same cost, and the table reports what the reduction costs rather than which aggregation performs best.

\begin{table}[t]
\centering
\caption{\textbf{Aggregation unit.} Patch count matched, only the aggregation differs. Worst err is the worst-class error, the largest per-class false-positive rate in \%, against a target of $\alpha_c = 1.75\%$.}
\label{tab:app:aggregation}
\footnotesize
\setlength{\tabcolsep}{3pt}
\begin{tabular*}{\columnwidth}{@{\extracolsep{\fill}}lccc@{}}
\toprule
Aggregation & Acc (\%)\,$\uparrow$ & M-F1\,$\uparrow$ & Worst err\,$\downarrow$ \\
\midrule
Largest posterior & 97.61 & 0.9566 & 1.26 \\
Posterior mean & 97.77 & 0.9608 & 0.99 \\
\textbf{Binary vote} & \textbf{97.86} & \textbf{0.9624} & \textbf{0.99} \\
\bottomrule
\end{tabular*}
\vspace{-0.1in}
\end{table}

Both aggregations keep the magnitudes the reduction discards, and neither is more accurate than the vote. The mean holds the same worst-class error as the vote and is $0.09$~p.p.\ below it in accuracy. The largest posterior is $0.25$~p.p.\ below and raises the worst-class error to $1.26\%$ against the target of $1.75\%$, and the whole of that difference falls on the smallest class while three classes are recovered at the same rate or better.

\paragraph{(ii) The competing rate stays under the calibrated bound.}
The condition is $q_k^{(c)} \leq p_0^{(c)}$, and Sec.~\ref{app:increment} shows that it holds exactly when the expected factor of Eq.~(\ref{eq:app:increment}) is at most one, so we estimate that factor on images outside $c$. Over the positions the rule reads, its largest value is $0.90$ on the test split and $0.67$ on the calibration split, against the threshold of one.

The expectation in Eq.~(\ref{eq:app:increment}) is conditional on $\mathcal{F}_{k-1}$, so each estimate is made inside a group rather than over a whole split. The position $k$ and the number of votes the image has already cast for $c$ fix $S_{k-1}^{(c)}$ exactly, so those two numbers define the groups, and each estimate is a rate at a position rather than an average over positions. A group is used only when it holds at least $200$ images. This estimate covers the positions the rule reads, and Table~\ref{tab:app:correlation} counts the probability Eq.~(\ref{eq:app:ville}) bounds at any active patch of an image. Appendix~\ref{app:z} sweeps the margin of Eq.~(\ref{eq:app:p0}).

\paragraph{(iii) Dependence between votes.}
Table~\ref{tab:app:correlation} reports the intra-image correlation of the vote indicator, estimated as an intraclass correlation coefficient by an ANOVA decomposition with an unbalanced-design correction. The coefficient is between $0.244$ and $0.375$, so patches of the same image are correlated.

\begin{table}[t]
\centering
\caption{\textbf{Intra-image correlation and the rate Eq.~(\ref{eq:app:ville}) bounds.} Declared is the per-class false-positive rate of the system. Reaches $A$ is the rate at which the score of that class reaches the boundary at any active patch of an image outside it, which is the quantity Eq.~(\ref{eq:app:ville}) bounds. Both are in \% on the test split, against a target of $\alpha_c = 1.75\%$.}
\label{tab:app:correlation}
\footnotesize
\setlength{\tabcolsep}{3pt}
\begin{tabular*}{\columnwidth}{@{\extracolsep{\fill}}lccc@{}}
\toprule
Class & ICC $\rho$ & Declared & Reaches $A$ \\
\midrule
Duck down     & 0.267 & 0.99 & 0.85 \\
Duck feather  & 0.375 & 0.54 & 0.54 \\
Goose down    & 0.337 & 0.84 & 1.12 \\
Goose feather & 0.244 & 0.63 & 1.35 \\
\bottomrule
\end{tabular*}
\vspace{-0.1in}
\end{table}

That coefficient is not the quantity (ii) concerns. It is measured without conditioning on anything, while Eq.~(\ref{eq:app:increment}) conditions on $\mathcal{F}_{k-1}$, which already holds the votes the image has cast. Part of what the coefficient counts is absorbed by that conditioning.

Eq.~(\ref{eq:app:ville}) bounds one probability, that the score of a class reaches $A$ at some active patch of an image outside that class. We count that probability directly. Table~\ref{tab:app:correlation} gives it on the test split, where it runs from $0.54\%$ to $1.35\%$ against $\alpha_c = 1.75\%$, and it runs from $0.72\%$ to $1.26\%$ on the calibration split. Every class stays under the target on both splits, and on all $20$ resplits at the selected operating point. The declared rate in the same table is a different quantity, since the class whose score reaches $A$ is not always the first to reach it, and since the fallback of Sec.~\ref{sec:exp_details} decides images on which no score reaches $A$.

Three choices in the calibration are already conservative. $p_0^{(c)}$ is taken over the worst competing class rather than the average, Eq.~(\ref{eq:app:p0}) then raises it to the upper end of a one-sided interval, and the union bound of Eq.~(\ref{eq:app:union}) divides the budget by $|\mathcal{C}|$.

The coefficient is a measured quantity, so the boundary could be raised in proportion to it. Doing so raises the average patch count from $1.97$ to $3.12$ and the largest realized error from $0.99\%$ to $1.13\%$, and both rates stay under $\alpha_c$. The higher boundary produces both effects, since it sends more images past their last active patch, $4.37\%$ against $1.48\%$, and Eq.~(\ref{eq:app:ville}) does not cover those images. The rule we report reaches the same target on fewer patches.

\subsection{Design choices across resplits}
\label{app:variants}

Sec.~\ref{sec:exp:stopping} and Sec.~\ref{sec:exp:ordering} report accuracy and cost on the canonical split. Table~\ref{tab:app:resplit} runs the same variants on the $20$ resplits and reports, for each, the number on which every class stays under $\alpha_c = 1.75\%$.

\begin{table}[t]
\centering
\caption{\textbf{Valid resplits.} The number of the $20$ resplits on which every class stays under $\alpha_c = 1.75\%$. Accuracy and cost for the same variants are in Table~\ref{tab:component_substitution} and Table~\ref{tab:ordering}.}
\label{tab:app:resplit}
\footnotesize
\setlength{\tabcolsep}{3pt}
\begin{tabular*}{\columnwidth}{@{\extracolsep{\fill}}lc@{}}
\toprule
Variant & Valid resplits\,$\uparrow$ \\
\midrule
\multicolumn{2}{@{}l}{\emph{Stopping criterion}} \\
Budget, $K{=}2$   & 12/20 \\
Patience, $m{=}2$ & 15/20 \\
\textbf{SEAS}     & \textbf{20/20} \\
\midrule
\multicolumn{2}{@{}l}{\emph{Ordering criterion}} \\
Ascending variance & 0/20 \\
Sobel magnitude    & 20/20 \\
Laplacian response & 20/20 \\
\textbf{Descending variance} & \textbf{20/20} \\
\bottomrule
\end{tabular*}
\vspace{-0.1in}
\end{table}

A deployment calibrates once on one split, so the count reports whether a variant holds the target on the division it receives rather than only on the one it was measured on. The variants that stop when the accumulated score reaches $A$ and read textured patches first hold it on all $20$ resplits. The two stopping rules that read less of the score do not, and reading the patch sequence in ascending order holds it on no resplit.

\section{Operating parameters}
\label{app:parameters}

Sec.~\ref{sec:exp_details} lists the three values the rule leaves open, and this section sweeps each of them. Every sweep is run on $20$ resplits of the calibration and validation sets and never on the test split, so none of the three is set on the data the results are reported on. The three have different roles, so they are selected on different grounds.

The target error rate $\alpha$ is an operational input. It states the per-class rate the operator requires, and Eq.~(\ref{eq:boundary}) converts it into the boundary in closed form. Its sweep therefore reports which values the rule holds rather than selecting one on accuracy.

The background-filter threshold $\tau_{\mathrm{bg}}$ is the lower bound on patch pixel standard deviation below which a patch is dropped before any forward pass. It does not enter the boundary. It decides which regions reach the classifier, so it is selected on accuracy among the settings that hold the target.

The margin level $z$ sets how far Eq.~(\ref{eq:app:p0}) raises $p_0^{(c)}$ above its point estimate. It is a safety term for the condition of Appendix~\ref{app:increment} rather than a term selected for performance.

\subsection{Target error rate}
\label{app:alpha}

\begin{figure}[htbp]
  \centering
  \setlength{\abovecaptionskip}{4pt}
  \setlength{\belowcaptionskip}{0pt}
  \vspace{-4pt}
  \includegraphics[width=\linewidth]{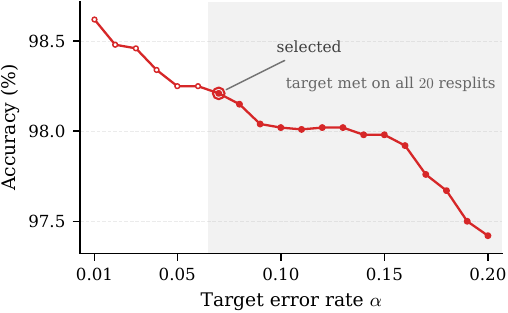}
  \caption{\textbf{Sensitivity to $\alpha$.} Shading marks the values that meet the target on all $20$ resplits, and open markers those that do not. Accuracy is measured on those resplits rather than on the test split. The operating point is the tightest of the shaded settings.}
  \label{fig:app:alpha_sweep}
  \vspace{-0.14in}
\end{figure}

The target error rate $\alpha$ is swept over $[0.01, 0.20]$, and Fig.~\ref{fig:app:alpha_sweep} reports the result. A setting is feasible only when every class stays under $\alpha_c$ on every resplit, so one resplit that misses the target rules the setting out. The shaded band holds the settings that pass, and it begins at $\alpha = 0.07$.

What closes the band on the left is the rate the system realizes rather than its accuracy. That rate stays between $0.85\%$ and $1.02\%$ over $[0.01, 0.13]$ while $\alpha_c = \alpha/4$ moves from $0.25\%$ to $3.25\%$, so the requirement changes by more than ten times while the realized rate moves by $0.17$~p.p. Below the band the requirement drops under that rate, and the figure shows accuracy rising there rather than falling.

Averaged over the resplits the realized rate first falls under the target at $\alpha = 0.04$, and the band nevertheless begins at $\alpha = 0.07$. Feasibility is judged on every resplit rather than on their average, so the target has to clear the worst one. That resplit realizes $1.547\%$, and $\alpha = 0.07$ is the tightest setting whose $\alpha_c = 1.75\%$ passes it.

We operate at $\alpha = 0.07$. Eq.~(\ref{eq:boundary}) makes the boundary decrease with $\alpha$, so every looser value in the sweep is held as well and reaches it on no more patches, and the selection therefore takes the most conservative end of the feasible range. The realized rate is lowest there as well, at $0.941\%$.

\subsection{Background filter threshold}
\label{app:bgthr}

\begin{figure}[htbp]
  \centering
  \setlength{\abovecaptionskip}{4pt}
  \setlength{\belowcaptionskip}{0pt}
  \vspace{-4pt}
  \includegraphics[width=\linewidth]{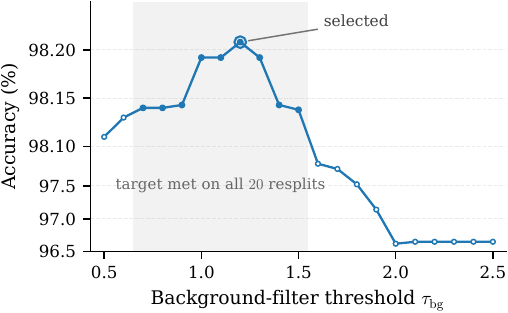}
  \caption{\textbf{Sensitivity to $\tau_{\mathrm{bg}}$} at $\alpha = 0.07$. Shading, markers and accuracy as in Fig.~\ref{fig:app:alpha_sweep}. The vertical axis is expanded above $98.10\%$, since the settings that meet the target lie within $0.07$~p.p.\ of one another.}
  \label{fig:app:std_thr_sweep}
  \vspace{-0.14in}
\end{figure}

\begin{figure*}[t]
  \centering
  \setlength{\abovecaptionskip}{4pt}
  \setlength{\belowcaptionskip}{0pt}
  \vspace{-4pt}
  \includegraphics[width=0.96\textwidth]{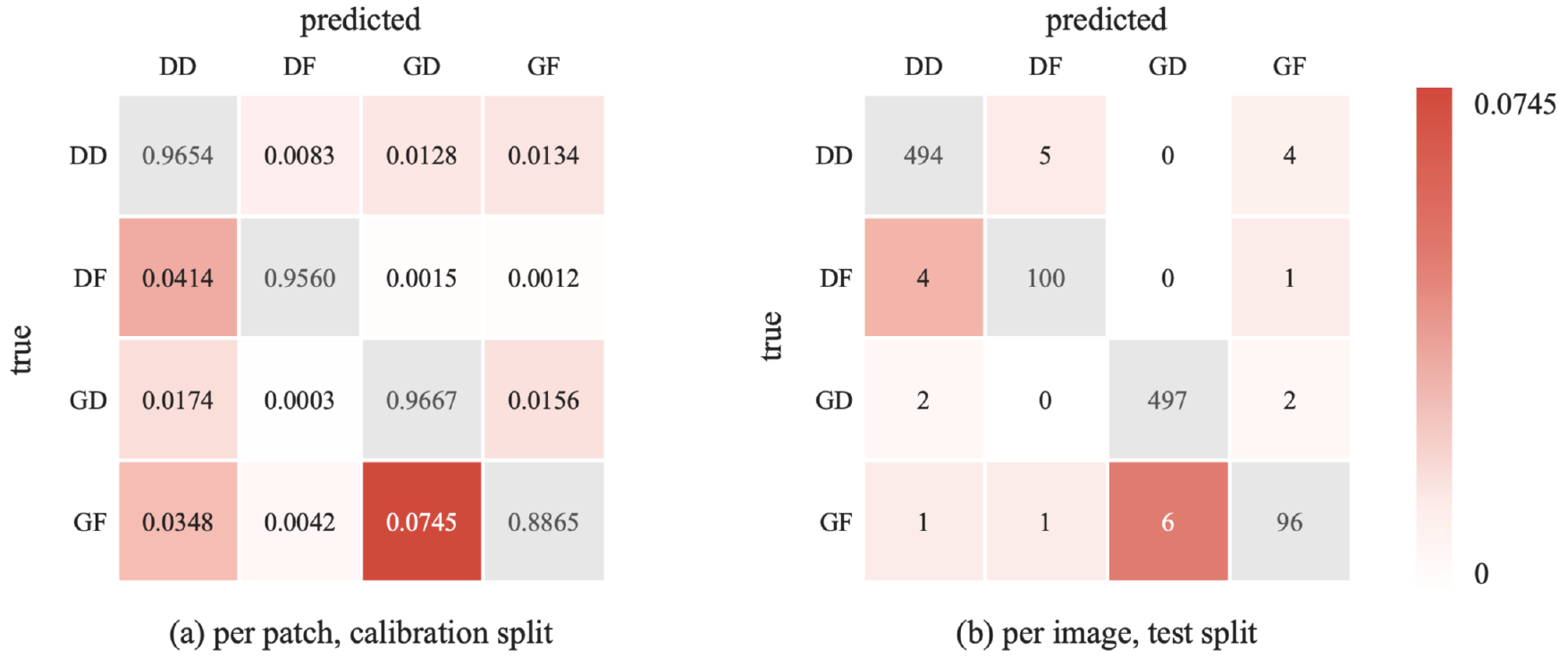}
  \caption{\textbf{Confusion at the two levels the rule works on.} (a) The row-normalized $\mathbf{R}$ of $f$ over the $33{,}589$ active patches of the calibration split, from which Eqs.~(\ref{eq:p1})--(\ref{eq:p0}) take the two rates. (b) SEAS on the $1{,}213$ test images, in image counts, with the fallback images of Sec.~\ref{sec:exp_details} included. Rows are the class of the source image, columns the class assigned, and DD, DF, GD and GF abbreviate the four classes. The diagonal is shaded apart in both panels, and the off-diagonal cells of both are shaded on one scale of row-normalized rate.}
  \label{fig:app:cm}
  \vspace{-0.14in}
\end{figure*}

The threshold $\tau_{\mathrm{bg}}$ is swept at $\alpha = 0.07$, and Fig.~\ref{fig:app:std_thr_sweep} reports the result. The shaded band runs from $0.7$ to $1.5$ and closes at both ends where the worst resplit crosses $\alpha_c$. Inside it that resplit stays at or below $1.688\%$ against $\alpha_c = 1.75\%$, and outside it reaches $1.828\%$ at $0.6$ and $1.969\%$ at $1.6$, where the filter begins to discard patches that carry evidence. Past $2.0$ the filter leaves about one active patch per image and accuracy falls to $96.6\%$.

We select $\tau_{\mathrm{bg}} = 1.2$, the most accurate of the nine settings that hold the target. Their accuracies lie within $0.07$~p.p.\ of one another, so we also compare them resplit by resplit, which the design permits since the settings share a trained model and differ only in the filter. In every pairwise comparison the sweep permits, setting $1.2$ is the less accurate on at most $4$ resplits.

The same setting carries the lowest realized error in the sweep. Averaged over the $20$ resplits its worst-class error rate is $0.941\%$, against $0.948\%$ at $1.0$ and at $1.1$, $0.990\%$ at $1.3$ and $1.065\%$ at $1.5$. Accuracy and realized error select the same threshold.

Across $\tau_{\mathrm{bg}} \in [0.9, 1.5]$ the number of active patches falls from $32.90$ to $19.18$ while the average patch count moves by only $0.12$, so the patches the filter removes are largely patches the stopping rule was not reaching.

\subsection{Margin level}
\label{app:z}

The margin of Eq.~(\ref{eq:app:p0}) is swept from $z = 0$ to $z = 2.576$ with the other two parameters held at their selected values. Accuracy and the realized error rate do not change anywhere in the sweep, and the target is held on all $20$ resplits at every $z$. The average patch count is constant to three decimals except at $z = 2.576$, where it rises by $0.012$.

The margin therefore does not raise accuracy and is not selected for it. Its role is to make $p_0^{(c)}$ an upper estimate of the competing rate rather than a point estimate, which is the condition required by Eq.~(\ref{eq:app:condition}) and what Appendix~\ref{app:verification} checks directly.

Among the values that leave the system unchanged we take the conventional one-sided $95\%$ level, $z = 1.645$, rather than the smallest that holds the target.

\section{Calibrated rates and error structure}
\label{app:rates}

This section reports the numbers the rule runs on. Sec.~\ref{app:Rtable} gives the two rates each class receives and the step and stopping point they set, and Sec.~\ref{app:errors} gives the errors that remain on the test split.

\subsection{The two rates per class}
\label{app:Rtable}

Sec.~\ref{sec:sequential_stopping} builds the rule from two rates per class, and this subsection reports the values they take. Fig.~\ref{fig:app:cm}(a) is the row-normalized confusion matrix $\mathbf{R}$ of $f$ over the active patches of the calibration split, counted as Sec.~\ref{app:setup} describes, and Table~\ref{tab:app:rates} applies Eqs.~(\ref{eq:p1})--(\ref{eq:p0}) to it. The ordering $p_1^{(c)} > p_0^{(c)}$ that Sec.~\ref{app:setup} requires holds for every class here, with the diagonal entry at least $11.7$ times the raised competing rate, and it holds for every class on all $20$ resplits of Sec.~\ref{app:verification}.

\begin{table}[t]
\centering
\caption{\textbf{Calibrated rates and the increment they set.} $i^\ast$ is the class supplying the largest off-diagonal entry of column $c$, and $p_0^{(c)}$ raises that entry by a one-sided margin at $z = 1.645$. Step is the amount a vote for $c$ adds to $S^{(c)}$ by Eq.~(\ref{eq:llr}), and Votes is the number of votes for $c$ that reaches $A = 4.0456$.}
\label{tab:app:rates}
\footnotesize
\setlength{\tabcolsep}{3pt}
\begin{tabular*}{\columnwidth}{@{\extracolsep{\fill}}lccccc@{}}
\toprule
Class & $p_1^{(c)}$ & $i^\ast$ & $p_0^{(c)}$ & Step & Votes \\
\midrule
Duck down     & 0.9654 & DF & 0.0470 & 3.0224 & 2 \\
Duck feather  & 0.9560 & DD & 0.0096 & 4.6010 & \textbf{1} \\
Goose down    & 0.9667 & GF & 0.0823 & 2.4635 & 2 \\
Goose feather & 0.8865 & GD & 0.0174 & 3.9308 & 2 \\
\bottomrule
\end{tabular*}
\vspace{-0.1in}
\end{table}

The four classes do not receive the same rule. $p_0^{(c)}$ ranges from $0.0096$ to $0.0823$, so the increment a vote adds ranges from $2.4635$ to $4.6010$, and the number of votes that reaches $A$ is one for duck feather and two for the other three. That number follows from the calibration split rather than from a choice, and the average patch count of each class follows it, at $1.067$ for duck feather against $2.010$, $2.046$ and $2.260$ for the others. A rule that fixes a patch count in advance carries one number for all four classes and has no source for a different one.

Declaring a class on one vote does not carry a higher error rate for that class. Duck feather is the class the rule declares on a single patch, and its realized error rate is $0.54\%$, the lowest of the four in Table~\ref{tab:app:correlation}. The quantity that permits the stop on one vote is $p_0^{(c)} = 0.0096$, which is how often a patch of another class votes duck feather, so the rate that shortens the test is also the rate that governs its error.

\subsection{Where the errors fall}
\label{app:errors}

Fig.~\ref{fig:app:cm}(b) reports the image-level confusion matrix. The $26$ errors are not spread evenly over the two axes the task turns on. Seventeen confuse down with feather within one species, four confuse the two species at the same part, and five differ on both. The part axis therefore carries most of the remaining error.

Eq.~(\ref{eq:app:ville}) bounds the decisions the rule makes by crossing $A$, and Sec.~\ref{app:assumptions} places the images decided otherwise outside it. The $18$ test images whose active patches are exhausted before any score reaches $A$ are decided by $\argmax_c S_T^{(c)}$. Eleven belong to duck down, six to goose down and one to goose feather, and none to duck feather, the class a single vote declares.

Seventeen of the eighteen are classified correctly. On the $1{,}195$ images the rule declares by crossing $A$, accuracy is $97.91\%$.

\end{document}